\documentclass[a4paper,fleqn]{cas-sc}

\usepackage[authoryear,longnamesfirst]{natbib}

\usepackage{tabularx}
\usepackage{subcaption}

\input{glyphtounicode}
\begin{document}
\let\WriteBookmarks\relax
\def\floatpagepagefraction{1}
\def\textpagefraction{.001}

\shorttitle{Evaluating AlphaEarth Foundations for Tree Genus or Species Classification: Site Effects and Label Transfer}
\shortauthors{Hadinata et~al.}

\title [mode = title]{Evaluating AlphaEarth Foundations for Tree Genus or Species Classification: Site Effects and Label Transfer}

\author[1,2]{Patrick N. Hadinata}
\cormark[1]
\ead{pnhadinata11@ucla.edu}
\credit{Conceptualization, Methodology, Software, Formal Analysis, Investigation, Data Curation, Visualization, Writing -- Original Draft, Writing -- Review \& Editing}

\affiliation[1]{organization={University of California, Los Angeles},
            city={Los Angeles},
            state={CA},
            country={USA}}

\affiliation[2]{organization={Los Alamos National Laboratory},
            city={Los Alamos},
            state={NM},
            country={USA}}

\author[2,3]{Zachary Crennen}
\ead{zcrennen@lanl.gov}
\credit{Conceptualization, Methodology, Software, Formal Analysis, Investigation, Data Curation, Visualization, Writing -- Review \& Editing}

\affiliation[3]{organization={University of California, San Diego},
            city={San Diego},
            state={CA},
            country={USA}}

\author[2,3]{Rodman R. Linn}
\ead{rrl@lanl.gov}
\credit{Supervision, Writing -- Review \& Editing}

\author[2]{Adam Atchley}
\ead{aatchley@lanl.gov}
\credit{Supervision, Writing -- Review \& Editing}

\author[1]{Ertugrul Taciroglu}
\ead{etacir@ucla.edu}
\credit{Supervision, Writing -- Review \& Editing}

\cortext[1]{Corresponding author}

\begin{abstract}
Classifying tree genus or species is a decades-old problem essential for carbon accounting, biodiversity monitoring, and fire-risk assessment. Airborne hyperspectral and LiDAR campaigns can provide high-fidelity data locally, but scaling these methods to continental extents with frequent revisit remains challenging due to cost and logistical constraints. Satellite-only approaches, in contrast, have more frequent revisits. However, it has coarser resolution and requires rigorous data cleaning, bias correction, and spatial alignment. Recent advances in remote sensing foundation models, such as Google’s AlphaEarth Foundations (AEF), have generated dense multimodal embeddings that can mitigate this gap by accounting for heterogeneous data from various sources, but their effectiveness in discriminating tree species or genus remains unexplored. We benchmark AEF embeddings on NEON field inventories from several ecologically diverse U.S. sites, probing (i) cross-site consistency of species-specific embeddings, (ii) the effect of different classifier heads, (iii) performance relative to conventional multi-sensor satellite inputs, (iv) the usefulness of AEF alone for site-specific genus classification, (v) the benefit of adding tree-structure information, (vi) the effect of higher-spatial-purity ``pure-pixel'' subsets, (vii) transferability from GBIF occurrence records, and (viii) the effect of restricting the prediction set using prior information on locally occurring taxa. The results show that AEF embeddings provide useful species or genus information when labels are sufficient locally. We show that AEF embeddings outperform traditional multisensor baselines and adding supplementary structural information or finer-resolution pixel selections only adds a modest improvement. However, transferring these species or genus information to large scale regions requires substantially better spatial and temporal sampling.
\end{abstract}

\begin{highlights}
\item AlphaEarth embeddings outperform conventional multisensor satellite inputs.
\item Embeddings encode strong site context, limiting generalization to distant sites.
\item Tree-structure information and pixel purity add only modest further gains.
\item Transfer from GBIF to NEON is modest and depends on the genus set.
\item Broader label coverage across sites is needed for scalable genus mapping.
\end{highlights}


\maketitle

\section{Introduction}

Information on the spatial distribution of tree species is critical for a wide range of ecological and environmental applications. Tree species classification supports biodiversity assessment, biomass estimation, ecosystem and climate-response modeling, and invasive species monitoring, as species identity governs variation in forest structure, productivity, and ecological function \citep{f15050852, Beugnon2025, BAI2024112639, Qiao2023}. In the context of wildland fire, the composition of tree species is particularly important, as species differ substantially in fuel structure, above-ground biomass, bulk density, moisture content, bark characteristics, and regeneration strategies, all of which influence fire behavior and its ecological impact \citep{Agee1996, ScottBurgan2005}. Accurate spatially explicit mapping of tree species enables improved fuel characterization, fire behavior modeling, risk assessment, and post-fire management planning \citep{Keane2001, keeley2025sequoia}. This level of detail is important for improving next-generation fire behavior models, which require species-dependent fuel properties \citep{coen2013cawfe,coen2013wrf,FIRETEC,QUICFIRE}. 

To support large-scale wildland fuel modeling, we restrict our analysis to spatially continuous, large-scale earth observation data and exclude airborne or UAV-based data from inference. Although there are national datasets that describe forest fuels at coarse spatial resolutions \citep{USFS_TreeMap, USFS_TreeMap_Marcot, USFS_TreeSpeciesParameters}, they rely on coarse spatial imputation techniques and, as such, bear high levels of uncertainty.

Previous efforts in satellite-based tree species classification have focused primarily on multispectral imagery, leveraging interspecific differences in spectral reflectance \citep{FERREIRA2019119, rs13030479, GougeonLeckie2006}. With the recent release of Google’s AlphaEarth Foundations (AEF) embedding field model \citep{brown2025alphaearthfoundationsembeddingfield}, we investigate whether a geospatial foundation model trained on heterogeneous Earth Observation (EO) data can provide additional discriminatory power and generalization beyond conventional satellite indices alone. AEF integrates information from multiple remote sensing modalities, including optical and SAR, as well as non-satellite data sources such as climate analysis outputs, land cover, and text-derived databases, into global dense annual embedding representations. We hypothesize that this broader and more consistent contextual representation may help mitigate limitations imposed by spatial and temporal sparsity inherent to many satellite imagery sources and improve tree species and genus classification.

In this study, we investigate the use of AEF to classify tree species and genera. We examine how the spatial and temporal characteristics of AEF representations, the inclusion of contextual information related to forest structure, and variability in training data availability and quality influence classification performance. We further benchmark AEF's performance against conventional satellite indices, assess the generalization of AEF-based models across forest inventory datasets, and discuss the limitations of publicly available datasets. Finally, we interpret these results through a distributional view of species ro genus mapping, in which sparse, site-conditioned supervision limits how well the observed feature distributions represent the broader population (Section~\ref{sec:distributional_view}).

\section{Related Work}

High species classification accuracy has been achieved using airborne remote sensing, particularly through the integration of hyperspectral imagery and airborne LiDAR. Fine spectral detail enables the discrimination of subtle differences in leaf chemistry and canopy reflectance, while LiDAR provides detailed 3D crown structure \citep{FASSNACHT201664, Dalponte2016}. These complementary data sources support meaningful species classification and have shown strong performance in all types of forests \citep{MAYRA2021112322, Michalowska2021}. Such results establish that crown-level species identification is feasible when rich spectral and structural information is available. However, airborne data acquisition is spatially limited, costly, and temporally irregular, restricting its applicability to consistent large-scale forest monitoring \citep{FASSNACHT201664}. In addition, many studies lack an evaluation of the transferability of their models to distant sites with different biophysical settings. Although airborne approaches provide strong results for site-specific use, they do not directly address the need for large-scale methods capable of repeatable continental-scale coverage. 

Tree species classification from spaceborne multispectral imagery has been widely demonstrated at regional scales, but its performance is strongly site-specific. Multispectral approaches perform well in relatively homogeneous stands, for large crowns, or where seasonal differences enhance spectral separability; however, structural complexity and high species diversity commonly reduce classification accuracy \citep{f15050852, FASSNACHT201664}. Spectral blending and sub-crown heterogeneity lead to mixed pixels and within-crown spectral variability, which diminishes per-pixel separability and complicates crown-scale inference \citep{ESKERB2014, ZHANG2006129}. Because crown-level features are extracted from delineated crown segments, errors in crown boundaries can affect classification outcomes \citep{FASSNACHT201664, Ke10092011}. Shadowing and illumination effects induced by adjacent trees and topography distort canopy reflectance and can bias species predictions without careful correction \citep{Zuo2025, rs12142178}. Finally, phenological timing strongly influences spectral signatures; although multi-temporal acquisitions can improve discrimination, inconsistent acquisition timing and limited temporal sampling may obscure interspecific contrasts \citep{ZENG2020111511}. Consequently, while multispectral satellite imagery enables useful site-specific species mapping, achieving robust and generalizable crown-level classification across heterogeneous landscapes remains challenging \citep{FASSNACHT201664}.

Crown structural information, such as Canopy Height Models (CHMs) and derived attributes including tree height and crown radius, is valuable for both crown delineation and species/genus classification. CHM rasters can be used to segment individual tree crowns and improve alignment between remote sensing observations and biologically meaningful units \citep{Woolsey}. Because tree species/genus exhibit characteristic differences in height, crown geometry, and vertical foliage distribution, structural metrics can provide complementary information to spectral features when discriminating among taxa \citep{Michalowska2021, mcgaughey2024tree, HAKULA2023100039}. Spaceborne LiDAR and SAR instruments provide important measurements of forest structure from plot to stand scales, but their spatial resolution generally limits direct application to individual tree crown analysis \citep{DUBAYAH2020100002, TORRES20129, joshi2017understanding}. To address this limitation, sub-meter canopy height estimation approaches have been developed that use deep neural networks to infer fine-scale canopy structure from satellite or aerial imagery, with supervision from airborne LiDAR \citep{Morford2025.12.12.694075, abolt2025deep}. These products enable estimation of tree-level structural attributes in settings where airborne LiDAR is unavailable, supporting crown-level analysis within satellite-only workflows.

In response to the growing scale and heterogeneity of Earth Observation (EO) data, geospatial foundation models have emerged as general-purpose representations designed to support a wide range of downstream tasks \citep{brown2025alphaearthfoundationsembeddingfield, Guo_2024_CVPR, wu2025semantic, zhu2025skysense, luo2024skysensegpt, feng2025tesseratemporalembeddingssurface}. These models are trained on large and diverse datasets, and have demonstrated strong performance in applications such as land-cover classification, change detection, crop mapping, and estimation of biophysical variables \citep{ma2026harvesting, seydi2025deep, fang2026application, cai2026annual}. Their large-scale multimodal pretraining enables effective transfer to tasks with limited labeled data, which is particularly valuable in ecological settings where ground truth data is sparse. Google's AlphaEarth Foundations (AEF) provides one such globally distributed embedding product, available from 2017-2024. In their initial evaluation, the AlphaEarth team reported limited performance for tree genus classification using a simple k-nearest neighbors classifier, with balanced accuracy below 25\% for 39 genera \citep{brown2025alphaearthfoundationsembeddingfield}. However, their cross-site generalizability, performance on limited genera, species-discrimination performance, mixed-pixel analysis, and crown-level representations remain underexplored.

\section{Data}

\subsection{Field-based forest inventory data}
The USFS Forest Inventory and Analysis (FIA)  program is the most comprehensive long-term inventory of US forests \citep{USDA_NFI_overview_2025}. FIA contains over 300,000 plots across the US, roughly one per every 6,000 acres, spanning all 50 states and US territories. Extensive stratified random sampling across various land cover types gives FIA the greatest potential to address the domain adaptation problem in species mapping. For example, FuelVision's use of FIA surface fuel data addressed domain adaptation in California \citep{SHAIK2025104436}.  However, FIA plot locations are kept confidential as required by law \citep{Healey2011}, and access to them is restricted.

The National Ecological Observatory Network (NEON) \citep{NEON2026} is an NSF-funded, Battelle-operated ecological monitoring program. It hosts 20 sites, each representing a different ecosystem, spanning the continental US, Puerto Rico, and Hawaii over a 30-year timeframe \citep{NEONDesign}. It provides field-collected data on forest plots, including individual tree locations and species labels \citep{NEONVegStructure}. In addition to field measurements, hyperspectral imagery collected from aircraft, LiDAR, and high-resolution imagery are captured annually to inform structural and spectral forest composition \citep{NEONAOP}. NEON data (including tree locations) are free and openly available, but they are spatially sparse and restricted to a limited number of geographically discrete sites. Although NEON domains are designed to represent broad ecosystem types, each domain encompasses large and heterogeneous landscapes. As a result, measurements from NEON may serve well for site-specific use cases, but are not expected to fully represent spatial variability across an entire domain, particularly along eco-climatic and topographic gradients. 

The Global Biodiversity Information Facility (GBIF) is an international platform funded by various governments that provides open biodiversity data worldwide \citep{GBIFAbout}. It contains over 3.6 billion occurrence records spanning 120,000 datasets \citep{GBIFHome2020}, drawn from natural history museums, field observations, and citizen science \citep{GBIFAbout}. Much of the data are research-grade observations sourced from the iNaturalist citizen science platform, which undergo a community-based peer-review-like identification process \citep{GBIFCitizenScience2025, iNatDataQuality2025}. GBIF data is extremely abundant. However, it suffers from sampling biases, such as greater sampling density near urban areas and roads, as well as taxonomic and observer-preference biases driven by `species-hunting' behaviors \citep{Meyer2016,Boakes2010}. Useful analysis often requires bias correction or spatial thinning to mitigate these effects \citep{phillips2009sample}. Additionally, GBIF occurrence records may be subject to greater positional uncertainty, as citizen science observations often rely on consumer-grade GPS devices rather than professional survey instruments \citep{Geldmann2016}.

\subsection{AlphaEarth Foundations Earth Observation data}

AEF is a global-scale, multimodal geospatial foundation model, trained via self-supervised learning to produce dense, contextualized representations of the Earth’s surface. Unlike traditional approaches that rely on isolated optical bands or narrow spectral indices, AEF integrates a highly heterogeneous suite of EO data streams. Its training schema includes but is not limited to optical imagery, radar backscatter, topography data, climate data, and Wikipedia text descriptions. By jointly processing these modalities at scale, the model inherently learns to encode complex, nonlinear relationships between land surface phenology, structural geometry, and localized biophysical conditions.

AEF's output is a temporally aggregated, 64-dimensional vector embedding generated for each 10 × 10 m pixel on earth on an annual basis, distributed globally as a satellite embedding dataset available for observation years 2017-2024 \citep{brown2025alphaearthfoundationsembeddingfield}. Providing continuous coverage, these embeddings are explicitly designed to overcome the spatial discontinuities and acquisition irregularities inherent to spaceborne sensing. Because this 64-dimensional latent space distills cross-sensor context and broad environmental priors into a unified format, it may support downstream applications where high-fidelity labeled data are scarce. Consequently, AEF embeddings provide a generalizable feature space for tasks such as supervised classification, regression, and change detection, serving as a baseline to help bridge the geographic domain gaps frequently encountered in large-scale ecological mapping. 


\section{Methods}
\subsection{Research Questions}

\paragraph{Research Question 1.}
\textbf{Do AEF embeddings for a given species remain consistent across sites?}

We test whether AEF embeddings encode species identity more strongly than site context by examining whether individuals of the same species cluster together across geographically distinct NEON sites. We focus on three widespread taxa present at several sites—--ponderosa pine (\textit{Pinus ponderosa}), quaking aspen (\textit{Populus tremuloides}), and red maple (\textit{Acer rubrum})—--and construct a comparison set for each focal species that includes (i) the focal species sampled across multiple sites and (ii) one locally co-occurring taxon within each site to represent within-site interspecific variation. We filter trees to only consider those in approximately pure pixels. We define a pure pixel as an AEF raster pixel containing at least two trees of the same species, with all trees in that pixel being at least 10m away from any documented tree of a different species. This spatial purity filter is approximate due to incomplete tree documentation and potential geolocation errors.

\medskip
\noindent\textbf{Site--species separability metric (sample-size-weighted variance ratio).}

To quantify the relative magnitude of between-site variation within a species and within-site variation between species, we define a sample-size-weighted, $F$-like variance ratio:

\begin{equation}
F =
\frac{
\sigma^2_{\text{site} \mid \text{focal species}}
}{
\sigma^2_{\text{species} \mid \text{within site}}
}.
\end{equation}

Here, $\sigma^2_{\text{site} \mid \text{focal species}}$ denotes the between-site variance for the focal species, computed as the sample-size-weighted mean squared Euclidean distance between each site-specific centroid of the focal species and the overall centroid of that focal species across all sites.

Similarly, $\sigma^2_{\text{species} \mid \text{within site}}$ denotes the within-site interspecific variance, computed by first measuring the sample-size-weighted mean squared Euclidean distance between each species-specific centroid and the overall site centroid within a site, and then averaging these site-level quantities across sites.

All distances are computed in the full 64-dimensional AEF embedding space. A PCA-based model order (dimension) reduction is applied only for visualization.

\medskip
\noindent\textbf{Interpretation.}
$F < 1$ indicates that within-site interspecific variation exceeds between-site intraspecific variation, consistent with embeddings that primarily encode species identity across sites. Conversely, $F > 1$ indicates that site-driven variation dominates the embedding structure. Because one of our goals is to detect species-level structure that is stable across sites, lower values of $F$ are preferable, and values below 1 are of particular interest.

\paragraph{Research Question 2.}
\textbf{How do different classification heads compare when using AEF embeddings for local genus classification?}

Before comparing classifier heads, we first defined the shared AEF-based dominant-genus pixel dataset used in this and subsequent analyses. Here, we use NEON data because NEON provides consistent measurements and high-quality reference samples across sites. At each NEON site, stratified sampling based on land cover was used to represent the local genus or species distribution, and vegetation was measured within subplots ranging from 10 m $\times$ 10 m to 20 m $\times$ 20 m. First, we filtered the data to include only trees with full-sun or partially shaded canopy covers. Then, we excluded dead trees from the dataset. Because AEF is available at 10 m spatial resolution, we further preprocessed the dataset by assigning a single dominant genus to each AEF pixel based on the genus that contributed the majority of canopy coverage within that pixel. This step reduces duplicate training samples and prevents the same pixel from receiving conflicting labels from multiple trees. Since NEON records all qualifying trees within each plot, it provides sufficient information to estimate canopy dominance at the pixel level and define a dominant-genus label for each AEF pixel.

\begin{figure}[pos=htbp]
\centering
\includegraphics[width=\textwidth]{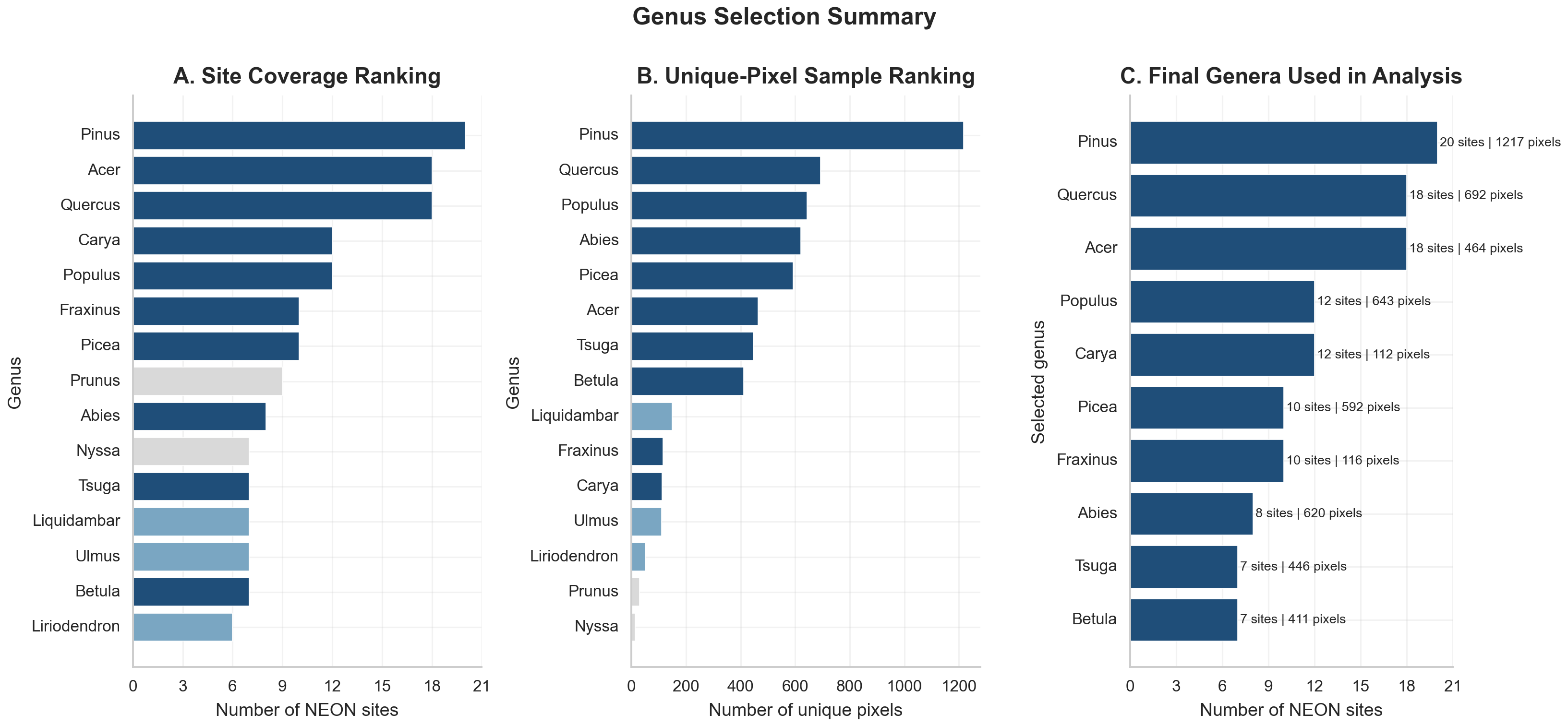}
\caption{
Genus selection summary after unique-pixel and summed-crown labeling.
(A) Site coverage ranking for the top 15 genera, shown as the number of NEON sites in which each genus is represented.
(B) Unique-pixel sample ranking for the same genera, shown as the number of unique pixels assigned to each genus. Unique pixels here indicate the genus that occupies the majority of each AEF point, considering canopy dominance.
(C) Final genera subset retained for the analysis, with each bar representing one selected genus and annotated by its number of sites and unique pixels.
Bar colors indicate selection status: dark blue denotes genera selected for the final analysis, light blue denotes genera that met the filtering criteria but were not included in the final top-10 set, and gray denotes genera that did not satisfy both filtering thresholds.
The final analysis used genera that met the minimum thresholds of 5 sites and 50 unique pixels, after which the top 10 genera were retained.
}
\label{fig:genus_selection}
\end{figure}

The NEON dataset from 2017 to 2024 contains approximately 84 genera, including common, rare, small-stature, and large-stature trees. To focus the analysis on genera with sufficient representation for model training, we summarized each genus by two quantities: the number of NEON sites in which it occurred and the total number of unique AEF pixels assigned to that genus. The genera were then ranked primarily by site coverage and secondarily by unique-pixel sample count. Genera that were not manually excluded and that met both minimum thresholds, at least 5 sites and at least 50 unique pixels, were retained as eligible. Manually excluded genera, for example, include \textit{Prunus}, which contains shrubs. The site threshold was intended to exclude genera with highly localized occurrence, since genera present at only a few sites are less suitable for evaluating patterns across multiple NEON sites. The pixel threshold was intended to exclude classes with too few samples for stable model training and class-level metric estimation. These thresholds were not intended as universal cutoffs, but as conservative data-quality filters designed to reduce instability caused by rare classes. From this eligible set, the top 10 genera were selected for the final analysis. The effects of each preprocessing and filtering step are summarized in Figure~\ref{fig:genus_selection}. These 10 genera also serve as the basis for subsequent analyses.

Using this AEF-based dominant-genus pixel dataset and ranked genus sequence, we benchmarked classifier performance as the task difficulty changed from the top 10 retained genera down to the top 2. For each top-$N$ setting, we restricted the dataset to the first $N$ genera in the ranked sequence, removed rows with missing AlphaEarth features or missing plot identifiers, and retained the same 64 AlphaEarth feature bands (A00--A63) as predictors. The response variable was genus identity, and grouped evaluation was defined by \textit{plotID} so that pixels from the same plot were never split between training and testing within a fold.

We compared seven classifiers: k-nearest neighbors ($k=7$), a linear support vector machine, a radialbasis function support vector machine, logistic regression, random forest, LightGBM, and TabPFN. Models were evaluated using repeated grouped cross-validation with 5-fold \texttt{StratifiedGroupKFold}, repeated 3 times with different random seeds. Within each fold, standardized models (k-nearest neighbours, both support vector machines, and logistic regression) were fit in pipelines with a \texttt{StandardScaler} estimated from the training fold only, whereas random forest, LightGBM, and TabPFN were trained on the raw AEF values. LightGBM used a binary objective for the top-2 setting and a multiclass objective otherwise. If a held-out fold contained genera absent from the corresponding training fold, those test rows were excluded from that split.

For every model, repeat, and fold, we recorded accuracy, balanced accuracy, macro-F1, macro-precision, macro-recall, and Matthews correlation coefficient. Performance was summarized by averaging fold-level metrics within each top-$N$ and model combination. To identify the most consistently strong classifier across all task difficulty levels, we additionally computed rank-based summaries in which each model received one rank per metric at each top-$N$ setting and those six ranks were summed into a single rank score per setting; the overall rank score was then accumulated from top-10 down to top-2. Because all models were evaluated on the same AEF-only rows and the same grouped fold assignments at each top-$N$ level, differences in performance reflect classifier choice rather than variation in the underlying data partitions.

\paragraph{Research Question 3.}
\textbf{How does AEF perform in tree genus classification compared to a traditional multi-sensor baseline?}

In this section, we seek to determine whether AEF embeddings systematically outperform the multi-sensor baselines conventionally used in the literature for tree genus classification. Using the dominant-genus pixel dataset and top-10 genus set defined in the preceding classifier-head analysis, we compared AEF with conventional satellite inputs using a 5-fold plotwise cross-validation framework to reduce spatial leakage from neighboring pixels. All tests were performed using the 10 selected genera, and we ensured that every testing genus was also present in the training data.

The evaluated inputs included: AEF only (64 embedding features), Satellite all (topography + Sentinel-1 + seasonal optical indices + PALSAR), Topography only, Sentinel-1 only, Optical indices only, and PALSAR only. For the optical indices, we used two years of median-enhanced vegetation index (EVI) composites, yielding 8 data columns.

Because the preceding classifier-head comparison showed that TabPFN was one of the strongest and most balanced classifiers across task difficulty levels, all scenarios in this comparison used a TabPFN classifier. Performance was summarized using accuracy, macro-F1, macro-recall, macro-precision, and Matthews correlation coefficient (MCC).

\paragraph{Research Question 4.}
\textbf{Is AEF data alone useful for genus classification in site-specific cases with NEON data?}

To answer this question, we used the same dominant-genus pixel dataset and the ranked genus sequence established in RQ2, so that the site-specific analysis remained directly comparable to the earlier global analysis. RQ4 asks whether the AEF embeddings remain useful when evaluation is constrained to the site level, where local sample size is much more limited than in the combined dataset.

Because site-level evaluation requires stronger local support, we first used the nested genus-reduction experiment to identify a smaller, better-supported set of genera. Starting from the 10 genera selected in RQ2, we reduced the task from top-10 to top-2 by removing, at each stage, the genus with the lowest unique-pixel count among the remaining genera. This created a sequence of comparable top-$N$ tasks while keeping the most data-rich genera in the analysis. The goal of this step was not to estimate performance for all possible genus combinations of size $N$, but to examine how performance changed under a controlled reduction of the selected genus pool and to identify a smaller set that was more suitable for site-specific evaluation. Based on this experiment, the site-specific analysis was then carried out on the retained top-5 genera using only the 64 AEF embedding features, based on trade-off between task difficulty and genus coverage.

For the site-specific evaluation, we trained a single global TabPFN classifier with a 5-fold plotwise cross-validation schema. All pixels from the same plot remained in the same fold, reducing spatial leakage while allowing each qualified plot to contribute to held-out evaluation. In folds where a held-out genus was absent from the corresponding training split, those held-out rows were excluded from fold-level evaluation.

After cross-validation, all out-of-fold predictions were pooled and summarized separately for each site. To avoid unstable site-level estimates, we retained only sites with at least 2 genera, at least 10 plots, at least 20 pixels per genus, and at least 5 unique plots per genus. Site-level macro F1 and macro recall (reported here as balanced accuracy) were averaged only over genera present in the held-out truth labels for that site. Predictions assigned to genera absent from a site's truth labels still counted as errors, but absent truth classes were not averaged into the site macro metrics. Finally, site-level performance was compared against two random-chance baselines: a site-known random baseline, $1/n_{\mathrm{genera\ in\ site}}$, and a global random baseline, $1/n_{\mathrm{global\ genera}}$, to test whether AEF embeddings provided useful discriminatory information beyond chance under site-specific constraints.

\paragraph{Research Question 5.}
\textbf{Does adding tree structure information improve performance in genus classification?}

Because AEF data are provided at 10~m resolution, spectral information alone may not fully distinguish individual trees within spectrally similar or mixed canopy contexts. We therefore tested whether adding tree-structure information could improve genus classification by providing complementary information on canopy height and canopy texture.

For this analysis, we used the tree-level dataset assembled from the 2017--2024 merged files rather than the earlier dominant-pixel representation. No unique-pixel collapse was applied. Instead, tree-level rows were retained and filtered using structural consistency screens based on agreement between field and remote-sensing measurements. This included a height-consistency filter that required the absolute difference between field-measured height and the CHM maximum height to be at most 2 m. Genera were selected using the same threshold-based procedure as in RQ2. This yielded 7 retained genera: \textit{Pinus}, \textit{Quercus}, \textit{Populus}, \textit{Picea}, \textit{Acer}, \textit{Abies}, and \textit{Betula}, which were then ordered by sample count for the iterative top-$N$ experiments from top-7 to top-2.

Structural variables were derived beforehand from the NEON canopy height model (CHM) and associated crown polygons. Crown polygons were rasterized onto the 0.25~m CHM grid, and CHM values within each crown footprint were summarized using height distribution statistics and height percentiles. In addition, canopy texture was characterized using gray-level co-occurrence matrix (GLCM) features. A GLCM records how often neighboring CHM height values co-occur at a specified offset, allowing local spatial structure in the crown surface to be quantified. From these matrices, we retained contrast, dissimilarity, homogeneity, angular second moment (ASM), energy, entropy, and correlation at three pixel offsets (1, 2, and 4 pixels, corresponding to 0.25, 0.5, and 1.0~m), together with overall aggregated GLCM metrics. In the current merged dataset, all 53 requested structural variables were available and used in the modeling pipeline. The full set is listed in Table~\ref{tab:rq4_structural_features}.
 
We compared two feature configurations using the same TabPFN classifier. The first used only the 64 AEF embedding features. The second used the same AEF embeddings together with the structural variables listed in Table~\ref{tab:rq4_structural_features}. For each top-$N$ setting, rows were first restricted to the retained genera and then filtered for missing features across all AEF features, structural features, target labels, and plot identifiers, so that both feature configurations were evaluated on exactly the same observations. This ensured that any difference in performance reflected feature content rather than different patterns of missing data.

Model evaluation used a repeated, grouped, plotwise cross-validation with 5-fold \texttt{StratifiedGroupKFold}, repeated 3 times. Within each fold, test rows whose genera were absent from the corresponding training split were removed before evaluation. Performance summaries and inferential comparisons were carried forward for accuracy, macro-F1, and balanced accuracy.

To assess whether adding structural variables changed performance, we computed a paired score difference for each repeated grouped fold,
\begin{equation}
d_i = s^{(\mathrm{AEF+struct})}_i - s^{(\mathrm{AEF})}_i,
\end{equation}
where $s_i$ denotes the evaluation metric for fold $i$. For each top-$N$ setting, this produced up to 15 paired differences from 5-fold cross-validation repeated 3 times. We summarized these differences using their mean $\bar{d}$ and sample variance $s_d^2$.

Because repeated cross-validation folds are not independent, we did not use the naive paired $t$-test variance. Instead, we used the corrected repeated $k$-fold $t$-test with the Nadeau--Bengio variance correction as an approximate model-comparison test \citep{nadeau2003inference}. Let $n_i^{\text{train}}$ and $n_i^{\text{test}}$ denote the training and test sizes for paired evaluation $i$, and define the mean test-to-train ratio across repeated grouped folds as
\[
\bar{\rho} =
\frac{1}{n}
\sum_{i=1}^{n}
\frac{n_i^{\text{test}}}{n_i^{\text{train}}}.
\]
The corrected variance estimator was
\begin{equation}
\widehat{\mathrm{Var}}_{\mathrm{NB}}(\bar{d})
=
\left(\frac{1}{n} + \bar{\rho}\right)s_d^2,
\end{equation}
giving the corrected standard error
\begin{equation}
SE_{\mathrm{NB}}
=
\sqrt{
\left(\frac{1}{n} + \bar{\rho}\right)s_d^2
}.
\end{equation}
The corresponding test statistic was
\begin{equation}
t_{\mathrm{NB}}
=
\frac{\bar{d}}{SE_{\mathrm{NB}}}.
\end{equation}

All corrected repeated-$k$-fold tests were evaluated two-sided at $\alpha = 0.05$, using a $t$ distribution with $df=n-1$ degrees of freedom, where $n$ is the number of valid paired fold comparisons. When all 15 paired evaluations were available, this gave $df=14$ and a critical value of approximately
\begin{equation}
t_{0.975,14} \approx 2.145.
\end{equation}
For cases with fewer than 15 valid paired evaluations, the same procedure was applied using the corresponding $df=n-1$. The resulting $t_{\mathrm{NB}}$ statistic measures the corrected mean structural gain relative to its corrected standard error, where larger absolute values indicate stronger evidence that the gain differs from zero. Because corrected repeated-$k$-fold tests were computed across multiple top-$N$ settings and metrics, the analysis was treated as exploratory with no additional multiple-testing correction, so the reported $p$-values and confidence intervals should be interpreted as comparison-specific evidence rather than confirmatory evidence across the full set of related tests.

\begin{table}[pos=htbp]
\centering
\footnotesize
\setlength{\tabcolsep}{4pt}
\begin{tabularx}{\textwidth}{p{0.28\textwidth}X}
\toprule
Feature group & Variables used in the model \\
\midrule
CHM structural statistics &
\texttt{chm\_count\_px}, \texttt{chm\_min\_m}, \texttt{chm\_max\_m}, \texttt{chm\_mean\_m}, \texttt{chm\_median\_m}, \texttt{chm\_std\_m}, \texttt{chm\_var\_m2}, \texttt{chm\_range\_m}, \texttt{chm\_iqr\_m}, \texttt{chm\_cv}, \texttt{chm\_skew}, \texttt{chm\_kurtosis}, \texttt{chm\_entropy}, \texttt{chm\_relief\_ratio}, \texttt{chm\_rugosity\_m} \\
\addlinespace
CHM height percentiles &
\texttt{chm\_p05\_m}, \texttt{chm\_p10\_m}, \texttt{chm\_p25\_m}, \texttt{chm\_p50\_m}, \texttt{chm\_p75\_m}, \texttt{chm\_p90\_m}, \texttt{chm\_p95\_m}, \texttt{chm\_p99\_m} \\
\addlinespace
GLCM texture at 1-pixel offset (0.25~m) &
\texttt{glcm\_contrast\_d1px}, \texttt{glcm\_dissimilarity\_d1px}, \texttt{glcm\_homogeneity\_d1px}, \texttt{glcm\_asm\_d1px}, \texttt{glcm\_energy\_d1px}, \texttt{glcm\_entropy\_d1px}, \texttt{glcm\_correlation\_d1px} \\
\addlinespace
GLCM texture at 2-pixel offset (0.5~m) &
\texttt{glcm\_contrast\_d2px}, \texttt{glcm\_dissimilarity\_d2px}, \texttt{glcm\_homogeneity\_d2px}, \texttt{glcm\_asm\_d2px}, \texttt{glcm\_energy\_d2px}, \texttt{glcm\_entropy\_d2px}, \texttt{glcm\_correlation\_d2px} \\
\addlinespace
GLCM texture at 4-pixel offset (1.0~m) &
\texttt{glcm\_contrast\_d4px}, \texttt{glcm\_dissimilarity\_d4px}, \texttt{glcm\_homogeneity\_d4px}, \texttt{glcm\_asm\_d4px}, \texttt{glcm\_energy\_d4px}, \texttt{glcm\_entropy\_d4px}, \texttt{glcm\_correlation\_d4px} \\
\addlinespace
Aggregated GLCM features and scaling terms &
\texttt{glcm\_contrast}, \texttt{glcm\_dissimilarity}, \texttt{glcm\_homogeneity}, \texttt{glcm\_asm}, \texttt{glcm\_energy}, \texttt{glcm\_entropy}, \texttt{glcm\_correlation}, \texttt{glcm\_scale\_lo}, \texttt{glcm\_scale\_hi} \\
\bottomrule
\end{tabularx}
\caption{Structural features used in Research Question 4. CHM variables summarize crown height distribution and vertical structure, whereas GLCM variables summarize local canopy texture from co-occurrence patterns of neighboring CHM height values.}
\label{tab:rq4_structural_features}
\end{table}

\paragraph{Research Question 6.}
\textbf{Would higher spatial purity, induced by higher spatial resolution, of AEF pixels improve species classification performance?}

AEF's 10\,m spatial resolution is coarser than most individual tree crowns. Consequently, a single embedding pixel may contain multiple species, introducing spectral mixing that can degrade classification performance. To assess whether within-pixel species heterogeneity limits predictive accuracy, we evaluate performance under conditions designed to reduce potential mixing.

Because the native resolution of AEF embeddings cannot be modified, we approximate a higher-resolution scenario using a \emph{grove-based filtering} approach. We define a grove as a group of at least two trees of the same species located within 10\,m of one another and at least 10\,m from any tree of a different species. Pixels associated with such groves are treated as approximately “pure” with respect to species composition.

We emphasize that this procedure does not guarantee perfectly pure pixels. Unlabeled trees or understory vegetation may still occur within a 10\,m pixel. Rather than enforcing strict purity, our criteria provide a practical approximation that reduces the likelihood of multi-species mixing while preserving sufficient sample size for analysis. Stricter spatial isolation thresholds reduced the dataset size substantially and limited statistical power.

We compare classification performance between (i) the full dataset and (ii) the grove-filtered subset, where spectral mixing is expected to be reduced. If spectral mixing at 10\,m resolution constrains classification performance, grove-filtered samples are hypothesized to exhibit higher macro-$F_1$ scores.

\paragraph{Research Question 7.}
\textbf{Can a genus classification model trained on GBIF data perform well on NEON data?}

As GBIF provides substantially more labels than NEON, but with lower and more variable quality, we test whether a model trained on GBIF can generalize to NEON. The goal is to assess whether the broader and more continuous environmental coverage in GBIF can improve generalizability despite its different sampling biases, and to compare this transfer performance against both within-GBIF and within-NEON baselines.

To reduce near-road accessibility bias, we filtered the GBIF dataset using canopy cover information and retained only samples from areas with at least 40\% canopy cover. We further kept only observations with complete AlphaEarth Foundations (AEF) embeddings (A00--A63), source equal to \textit{iNaturalist Research-grade Observations}, and a valid genus label. After these filters, 19{,}891 samples remained, spanning 9 genera: \textit{Quercus}, \textit{Acer}, \textit{Pinus}, \textit{Betula}, \textit{Populus}, \textit{Abies}, \textit{Pseudotsuga}, \textit{Picea}, and \textit{Tsuga}. These genera were ordered by sample count in GBIF, and this GBIF-based order was used as the anchor sequence for all top-$N$ experiments from top-9 to top-2.

We compared three evaluation settings. First, GBIF$\rightarrow$GBIF used 5-fold stratified cross-validation within the filtered GBIF dataset. This setting measures source-domain learnability, namely whether the filtered GBIF observations contain genus-level signal in the AEF feature space. Second, GBIF$\rightarrow$NEON trained a TabPFN classifier on the full GBIF subset for each top-$N$ genus set and evaluated the trained model directly on NEON, without retraining. This setting measures cross-dataset transfer under a matched feature space and matched label space. Third, NEON$\rightarrow$NEON used 5-fold grouped cross-validation within NEON, with groups defined by \textit{plotID}, using the same GBIF-anchored genus set. This setting provides a target-domain reference for how well the same genera can be classified when the model is trained directly on NEON.

For all three settings, the classifier was TabPFN and the predictors were the same 64 AEF embedding features. Performance was summarized using balanced accuracy and macro-F1. This design separates three questions: whether GBIF contains learnable genus-level structure, whether that structure transfers to NEON, and how transfer performance compares with a model trained directly on NEON.

\paragraph{Research Question 8.}
\textbf{Does reducing the set of prediction classes given prior species information increase classification performance?}

A general model trained to classify a large species set may introduce unnecessary noise and confusion, particularly when many candidate species do not occur in a given region. Given prior coarse species distribution data, we can constrain the prediction set to genera that are ecologically plausible at a site. For example, when predicting tree genera in New Mexico and considering the USFS National Individual Tree Species Atlas \citep{USFS_TreeSpeciesParameters}, species such as Hickory, Redwood, or Maple may be excluded from the candidate set because they are unlikely to appear. We therefore consider two competing hypotheses: (1) a site-specific model may benefit from reduced confusion by restricting the label space to taxa present at that site, or (2) a global model may benefit from exposure to more data and improved generalization across sites.

To evaluate this, we select five NEON sites: YELL (WY), OSBS (FL), HARV (MA), LENO (AL), and UNDE (WI/MI), which represent distinct ecosystems and partially distinct species assemblages. Because the full set of 24 species complicated visualization and interpretation, we restrict our analysis to 11 genera that occur across these sites. We train a k-nearest neighbors (KNN) classifier using (i) pooled data from all sites (global model) and (ii) separate site-specific datasets (local models). Model evaluation is performed using 5 fold plotwise cross-validation.

For each model, we compute per-genus F1 scores from the aggregated cross-validation confusion matrices. The global model yields one F1 score per genus. For the site-specific approach, per-genus F1 scores are first computed separately within each site and then aggregated across sites using a support-weighted mean. We compare these per-genus F1 values between the global and site-specific models to assess whether restricting the candidate label set improves classification performance or whether training on pooled data yields superior generalization.

\section{Results}

Because individual research questions use different genus subsets, site selections, classifiers, and evaluation designs, their absolute performance values should not be compared directly; comparisons within each RQ are made under a common experimental setup.

\paragraph{Research Question 1.}
\textbf{Do AEF embeddings for a given species remain consistent across sites?}

\begin{figure}[pos=htbp]
    \centering
    \includegraphics[width=\linewidth]{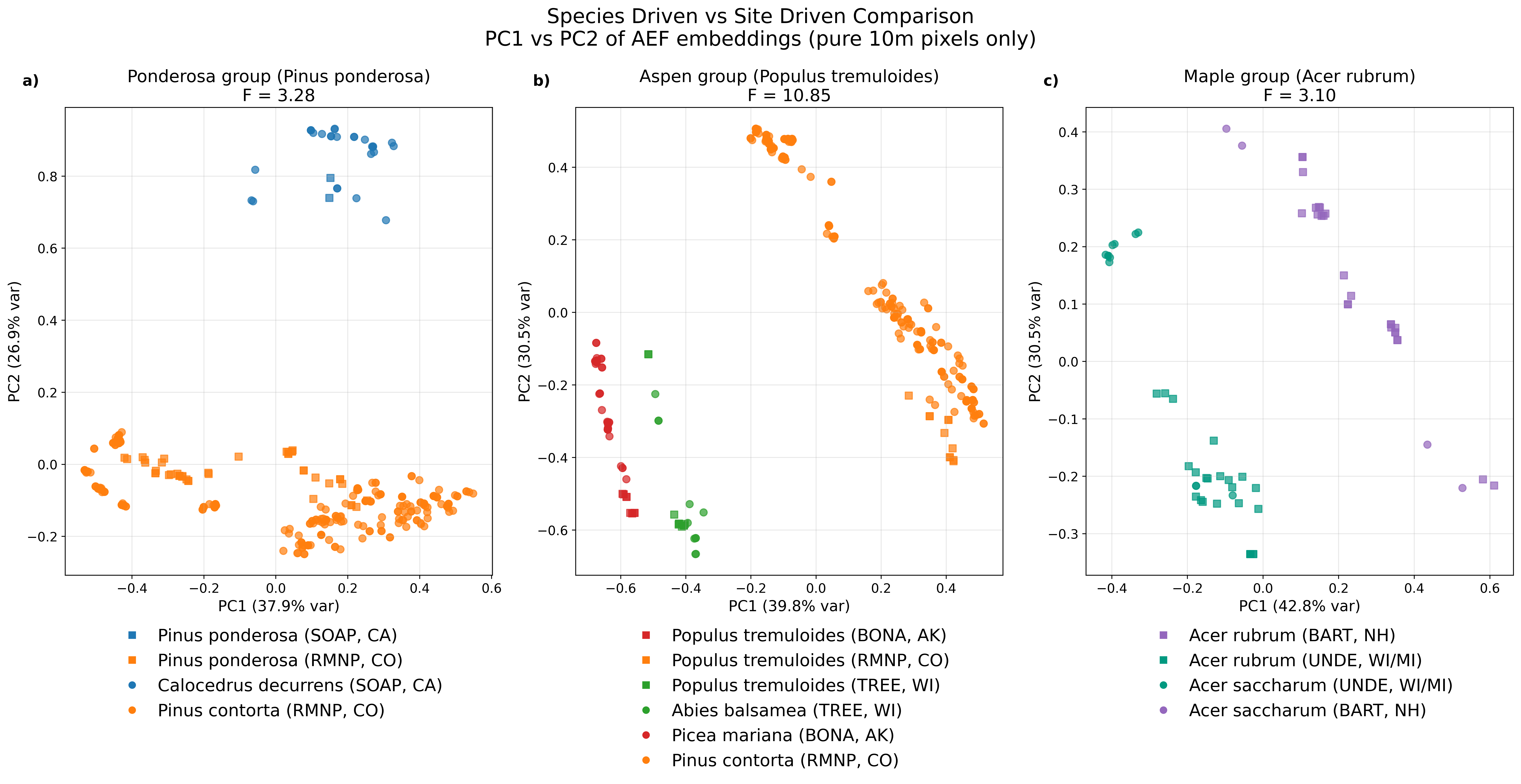}
    \caption{\textbf{Site-driven vs.\ species-driven structure in AlphaEarth Foundations (AEF) embedding space.}
    Each panel shows trees from multiple NEON sites projected onto the first two principal components (PC1--PC2) of their AEF embeddings. Color denotes site, and marker shape denotes whether the sample belongs to the focal species (squares) or to locally co-occurring comparison taxa (circles) included to represent within-site interspecific variation. The reported variance ratio ($F$) summarizes the relative magnitude of (i) between-site distances within the focal species and (ii) within-site distances between species, computed using Euclidean distances in the full 64-dimensional embedding space. In all three groups, clustering is dominated by site rather than species, yielding $F > 1$.}
    \label{fig:RQ1}
\end{figure}

Figure~\ref{fig:RQ1} shows PC1--PC2 projections of AEF embeddings for three focal species across multiple NEON sites. Across all three comparisons, samples cluster primarily by site (color) rather than by species identity (marker shape). Individuals of the same focal species sampled at different sites form distinct, non-overlapping clusters, indicating pronounced between-site shifts in embedding space.

This qualitative pattern is consistent with the corresponding variance ratio $(F)$: $F = 3.28$ for the ponderosa group, $F = 10.58$ for the aspen group, and $F = 3.10$ for the maple group. In all cases, $F > 1$, indicating that between-site variation within the focal species exceeds within-site separation among species. Note that these results are calculated when considering the full $R \in S^{64}$ space, and PCA was only used for the visualization in fig \ref{fig:RQ1}. Results showed higher $F$ values when ignoring pure pixel filtering, and were similar when using cosine similarity for comparison instead of euclidean distance. These results indicate that, for these species and sites, AEF embeddings are more sensitive to site context (or correlated environmental gradients) than to species identity at the individual-tree level. In other words, for distant sites, transferable biological signals remain weak.

\paragraph{Research Question 2.}
\textbf{How do different classification heads compare when using AEF embeddings for local genus classification?}

Classification performance generally improved as the number of target genera $N$ decreased from 10 to 2 across all classifiers (Table~\ref{tab:f1_all_models}). At $N = 10$, the best classifier (\textsc{TabPFN}) achieved a macro-averaged F1 score of 0.560 ($\pm$0.038) and an MCC of 0.577 ($\pm$0.052). By $N = 5$, the leading model (Random Forest) reached a macro-F1 of 0.758 ($\pm$0.037), and at $N = 2$ the top classifier (\textsc{LightGBM}) attained a macro-F1 of 0.882 ($\pm$0.035) and an MCC of 0.766 ($\pm$0.067).

\begin{table}[pos=htbp]
\centering
\caption{Mean macro-averaged F1 score ($\pm$ standard deviation) for each classifier across all top-$N$ genus settings, evaluated over 15 cross-validation folds (5-fold $\times$ 3 repeats). The best-performing model at each $N$ is shown in \textbf{bold}.}
\label{tab:f1_all_models}
\resizebox{\textwidth}{!}{%
\begin{tabular}{lrrrrrrr}
\toprule
$N$ & \textsc{TabPFN} & Random Forest & RBF SVM & Linear SVM & Log.\ Reg. & \textsc{LightGBM} & KNN ($k$=7) \\
\midrule
10 & \textbf{0.560 $\pm$ 0.038} & 0.523 $\pm$ 0.044 & 0.551 $\pm$ 0.039 & 0.554 $\pm$ 0.045 & 0.546 $\pm$ 0.040 & 0.519 $\pm$ 0.036 & 0.522 $\pm$ 0.041 \\
9  & \textbf{0.597 $\pm$ 0.051} & 0.560 $\pm$ 0.049 & 0.587 $\pm$ 0.057 & 0.575 $\pm$ 0.053 & 0.576 $\pm$ 0.045 & 0.558 $\pm$ 0.052 & 0.550 $\pm$ 0.052 \\
8  & \textbf{0.646 $\pm$ 0.030} & 0.623 $\pm$ 0.040 & 0.629 $\pm$ 0.036 & 0.619 $\pm$ 0.036 & 0.620 $\pm$ 0.039 & 0.619 $\pm$ 0.034 & 0.602 $\pm$ 0.034 \\
7  & 0.671 $\pm$ 0.030 & 0.666 $\pm$ 0.039 & \textbf{0.679 $\pm$ 0.037} & 0.670 $\pm$ 0.032 & 0.672 $\pm$ 0.031 & 0.651 $\pm$ 0.035 & 0.646 $\pm$ 0.028 \\
6  & 0.674 $\pm$ 0.043 & \textbf{0.685 $\pm$ 0.049} & 0.675 $\pm$ 0.044 & 0.673 $\pm$ 0.047 & 0.670 $\pm$ 0.045 & 0.670 $\pm$ 0.048 & 0.649 $\pm$ 0.049 \\
5  & 0.746 $\pm$ 0.030 & \textbf{0.758 $\pm$ 0.037} & 0.733 $\pm$ 0.028 & 0.750 $\pm$ 0.031 & 0.744 $\pm$ 0.038 & 0.742 $\pm$ 0.033 & 0.738 $\pm$ 0.035 \\
4  & 0.778 $\pm$ 0.038 & \textbf{0.794 $\pm$ 0.045} & 0.785 $\pm$ 0.039 & 0.788 $\pm$ 0.047 & 0.772 $\pm$ 0.047 & 0.782 $\pm$ 0.051 & 0.765 $\pm$ 0.053 \\
3  & \textbf{0.867 $\pm$ 0.031} & 0.862 $\pm$ 0.047 & 0.865 $\pm$ 0.042 & 0.853 $\pm$ 0.039 & 0.847 $\pm$ 0.043 & 0.867 $\pm$ 0.043 & 0.847 $\pm$ 0.049 \\
2  & 0.872 $\pm$ 0.037 & 0.874 $\pm$ 0.056 & 0.873 $\pm$ 0.045 & 0.864 $\pm$ 0.046 & 0.874 $\pm$ 0.042 & \textbf{0.882 $\pm$ 0.035} & 0.852 $\pm$ 0.062 \\
\midrule
Mean & 0.712 & 0.705 & 0.709 & 0.705 & 0.702 & 0.699 & 0.686 \\
\bottomrule
\end{tabular}%
}
\end{table}

\begin{table}[pos=htbp]
\centering
\caption{Best-performing model at each top-$N$ setting by macro-F1, with associated mean performance metrics across 15 cross-validation folds.}
\label{tab:best_per_n}
\begin{tabular}{clrrrr}
\toprule
$N$ & Best Model & F1 macro & Precision macro & Recall macro & MCC \\
\midrule
10 & \textsc{TabPFN}     & 0.560 & 0.589 & 0.596 & 0.577 \\
9  & \textsc{TabPFN}     & 0.597 & 0.636 & 0.624 & 0.591 \\
8  & \textsc{TabPFN}     & 0.646 & 0.697 & 0.652 & 0.623 \\
7  & RBF SVM             & 0.679 & 0.699 & 0.688 & 0.631 \\
6  & Random Forest       & 0.685 & 0.718 & 0.681 & 0.653 \\
5  & Random Forest       & 0.758 & 0.784 & 0.750 & 0.702 \\
4  & Random Forest       & 0.794 & 0.815 & 0.792 & 0.724 \\
3  & \textsc{TabPFN}     & 0.867 & 0.874 & 0.867 & 0.796 \\
2  & \textsc{LightGBM}   & 0.882 & 0.881 & 0.885 & 0.766 \\
\bottomrule
\end{tabular}
\end{table}

\begin{figure}[pos=htbp]
    \centering
    \includegraphics[width=\linewidth]{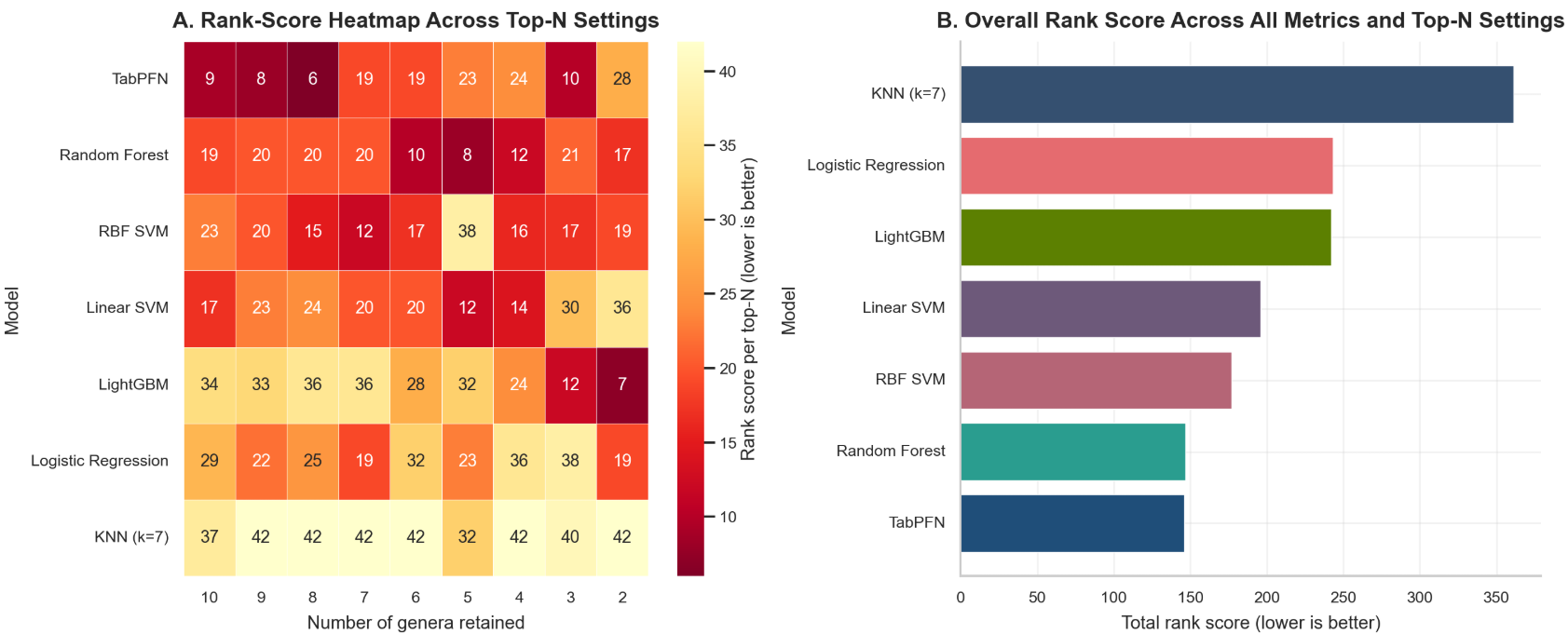}
    \caption{\textbf{Model ranking summary.}}
    \label{fig:modelranks}
\end{figure}

To compare classifiers across all $N$ settings simultaneously, ranks were assigned to each model per metric at each $N$ and summed to produce a total rank score (lower is better) spanning six metrics and nine $N$ values. The results are summarized in Table~\ref{tab:overall_rank} and Figure~\ref{fig:modelranks}. \textsc{TabPFN} and Random Forest were effectively tied, accumulating total rank scores of 146 and 147, respectively, out of a maximum possible of $6 \times 9 \times 7 = 378$. Both models achieved N-setting wins in different regions: \textsc{TabPFN} won four settings (primarily at high $N$ and $N = 3$), while Random Forest won three (the mid-range $N \in \{4, 5, 6\}$). The RBF SVM ranked third overall (177), with particular strength in recall and balanced accuracy. Linear SVM (196) and \textsc{LightGBM} (242) and Logistic Regression (243) occupied the middle tier; notably, \textsc{LightGBM}'s overall rank was penalised by weaker mid-range performance despite its strength at $N = 2$. KNN ($k = 7$) was the consistently weakest classifier, accumulating a total rank score of 361 and never achieving the top rank at any $N$ setting.

Overall, \textsc{TabPFN} and Random Forest were the strongest classifier heads across the full comparison. \textsc{TabPFN} produced the lowest total rank score, while Random Forest produced slightly higher accuracy and MCC in some settings. Because \textsc{TabPFN} was consistently strong across task difficulty levels, we used it as the fixed classifier for the subsequent feature-comparison analyses.

\begin{table}[pos=htbp]
\centering
\caption{Overall classifier comparison aggregated across all $N \in \{2, \ldots, 10\}$ settings. The total rank score is the sum of per-metric ranks (F1 macro, precision macro, recall macro, MCC, accuracy, balanced accuracy) across all nine $N$ settings; lower scores indicate consistently better performance. Mean metrics are averaged over all $N$ settings and all 15 cross-validation folds per setting. $N$-setting wins counts the number of top-$N$ settings where the model ranked first by the combined rank score.}
\label{tab:overall_rank}
\resizebox{\textwidth}{!}{%
\begin{tabular}{lrrrrrrrr}
\toprule
Model & Total rank score & $N$-setting wins & Mean F1 & Mean Precision & Mean Recall & Mean MCC & Mean Accuracy & Fit time (s) \\
\midrule
\textsc{TabPFN}     & \textbf{146} & 4 & \textbf{0.712} & \textbf{0.737} & 0.725 & 0.665 & 0.734 & 0.693 \\
Random Forest       & 147          & 3 & 0.705 & 0.735 & 0.704 & \textbf{0.672} & \textbf{0.745} & 0.681 \\
RBF SVM             & 177          & 1 & 0.709 & 0.729 & \textbf{0.722} & 0.660 & 0.729 & 0.103 \\
Linear SVM          & 196          & 0 & 0.705 & 0.719 & 0.712 & 0.662 & 0.736 & 0.178 \\
\textsc{LightGBM}   & 242          & 1 & 0.699 & 0.719 & 0.701 & 0.660 & 0.734 & 2.629 \\
Logistic Regression & 243          & 0 & 0.702 & 0.714 & 0.714 & 0.657 & 0.730 & 0.131 \\
KNN ($k$=7)         & 361          & 0 & 0.686 & 0.706 & 0.686 & 0.640 & 0.721 & 0.004 \\
\bottomrule
\end{tabular}%
}
\end{table}

\paragraph{Research Question 3.}
\textbf{\textbf{How does AEF perform in tree genus classification compared to a traditional multi-sensor baseline?} }

\begin{figure}[pos=htbp]
    \centering
    \includegraphics[width=\linewidth]{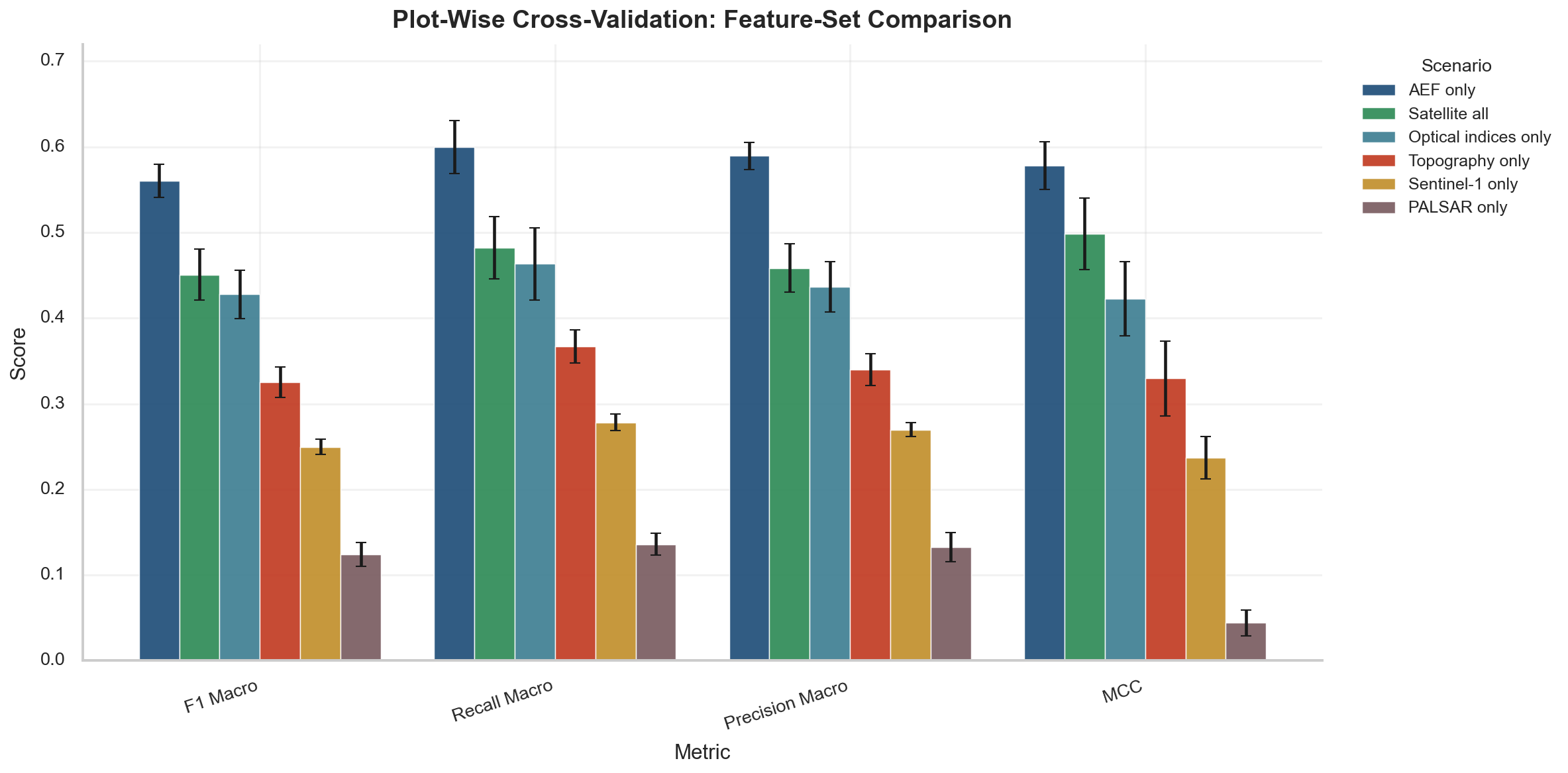}
    \caption{\textbf{AEF vs Multisensor Baseline Performance in NEON data.}}
    \label{fig:RQ2}
\end{figure}

\begin{table}[pos=htbp]
\centering
\caption{Comparison of feature scenarios for local tree genus classification on the selected-genus dataset. Values are mean $\pm$ standard deviation across evaluation folds. Bold indicates the best mean score for each metric.}
\label{tab:rq2_comparison}
\setlength{\tabcolsep}{4pt}
\renewcommand{\arraystretch}{1.15}
\resizebox{\textwidth}{!}{%
\begin{tabular}{lcccccc}
\toprule
Scenario & Features & Accuracy & Macro-F1 & Macro-Recall & Macro-Precision & MCC \\
\midrule
AEF only & 64 & $\mathbf{0.6286 \pm 0.0239}$ & $\mathbf{0.5605 \pm 0.0193}$ & $\mathbf{0.5997 \pm 0.0310}$ & $\mathbf{0.5896 \pm 0.0157}$ & $\mathbf{0.5783 \pm 0.0280}$ \\
Satellite all & 15 & $0.5706 \pm 0.0372$ & $0.4508 \pm 0.0297$ & $0.4823 \pm 0.0363$ & $0.4584 \pm 0.0282$ & $0.4983 \pm 0.0417$ \\
Optical indices only & 8 & $0.4906 \pm 0.0408$ & $0.4278 \pm 0.0284$ & $0.4636 \pm 0.0422$ & $0.4366 \pm 0.0295$ & $0.4227 \pm 0.0435$ \\
Topography only & 3 & $0.4107 \pm 0.0440$ & $0.3252 \pm 0.0175$ & $0.3668 \pm 0.0193$ & $0.3399 \pm 0.0188$ & $0.3295 \pm 0.0437$ \\
Sentinel-1 only & 2 & $0.3313 \pm 0.0343$ & $0.2497 \pm 0.0086$ & $0.2783 \pm 0.0099$ & $0.2698 \pm 0.0082$ & $0.2370 \pm 0.0248$ \\
PALSAR only & 2 & $0.1481 \pm 0.0127$ & $0.1240 \pm 0.0138$ & $0.1360 \pm 0.0126$ & $0.1326 \pm 0.0172$ & $0.0443 \pm 0.0152$ \\
\bottomrule
\end{tabular}%
}
\end{table}

Across all evaluation metrics, the AEF-only scenario achieved the strongest performance on the selected-genus dataset ($n = 7{,}866$ rows). Specifically, AEF-only produced a mean accuracy of 0.6286, macro-F1 of 0.5605, macro-recall of 0.5997, macro-precision of 0.5896, and MCC of 0.5783, as shown in Figure~\ref{fig:RQ2} and Table~\ref{tab:rq2_comparison}. Among the conventional feature baselines, ranking was consistent across all metrics: Satellite all performed best, followed by Optical indices only, Topography only, Sentinel-1 only, and PALSAR only. This indicates that conventional satellite-derived predictors retained useful information for local tree genus classification, particularly when multiple sources were combined, but none matched the predictive performance of AEF embeddings.

Overall, these results suggest that AEF provides a stronger representation for local tree genus classification than conventional satellite-derived inputs alone. In contrast, unimodal conventional baselines performed substantially worse, especially Sentinel-1 only and PALSAR only, indicating that no single conventional source captured sufficient discriminatory information on its own. Taken together, these findings suggest that the learned multimodal representation encoded by AEF is more effective than manually assembled conventional satellite features for this classification task. 

\paragraph{Research Question 4.}
\textbf{Is AEF data alone useful for genus classification in site-specific cases with NEON data?}

\begin{figure}[pos=htbp]
    \centering
    \includegraphics[width=\linewidth]{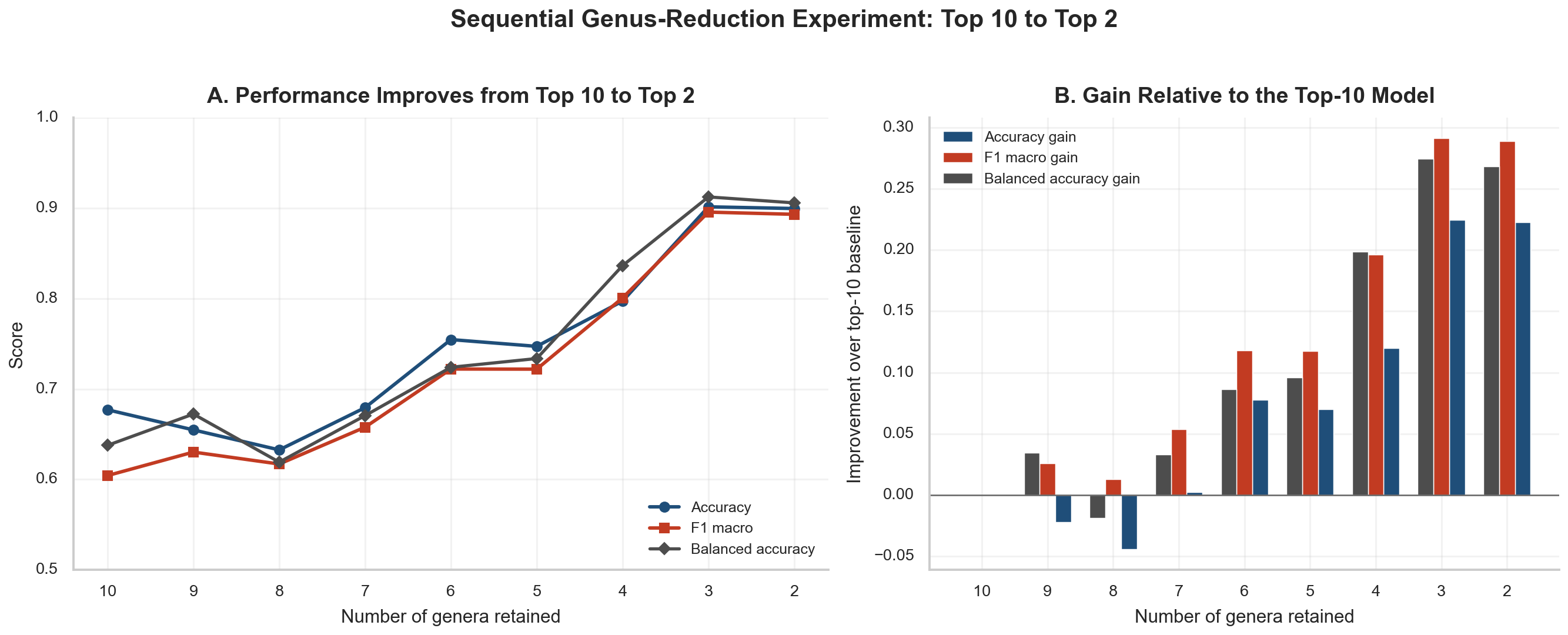}
    \caption{\textbf{Performance from Top-10 to Top-2 genera.}}
    \label{fig:genus_reduction}
\end{figure}

\begin{figure}[pos=htbp]
    \centering
    
    \begin{subfigure}[t]{0.48\textwidth}
        \centering
        \includegraphics[width=\linewidth]{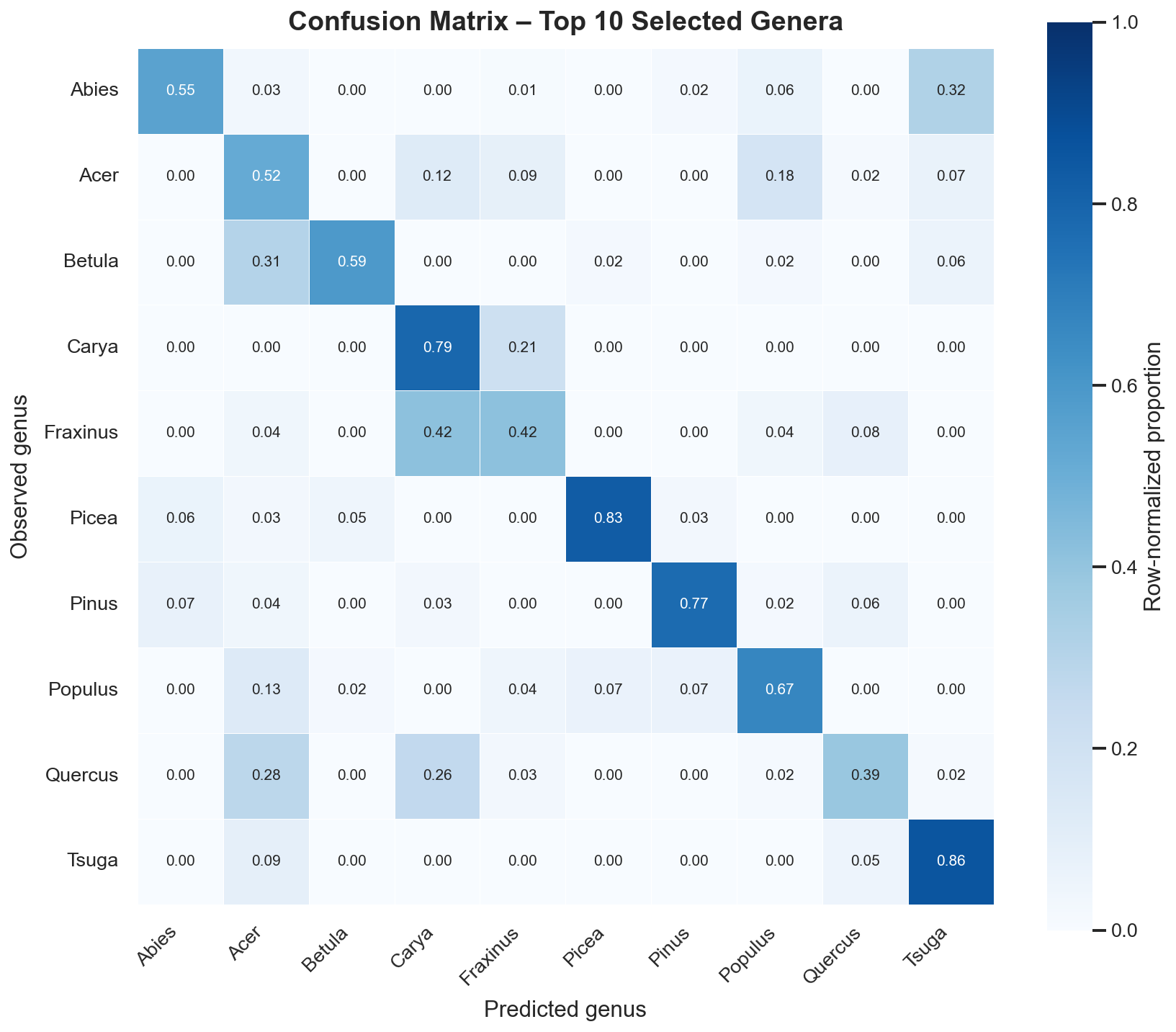}
        \caption{Top 10 genera}
        \label{fig:top10}
    \end{subfigure}
    \hfill
    \begin{subfigure}[t]{0.48\textwidth}
        \centering
        \includegraphics[width=\linewidth]{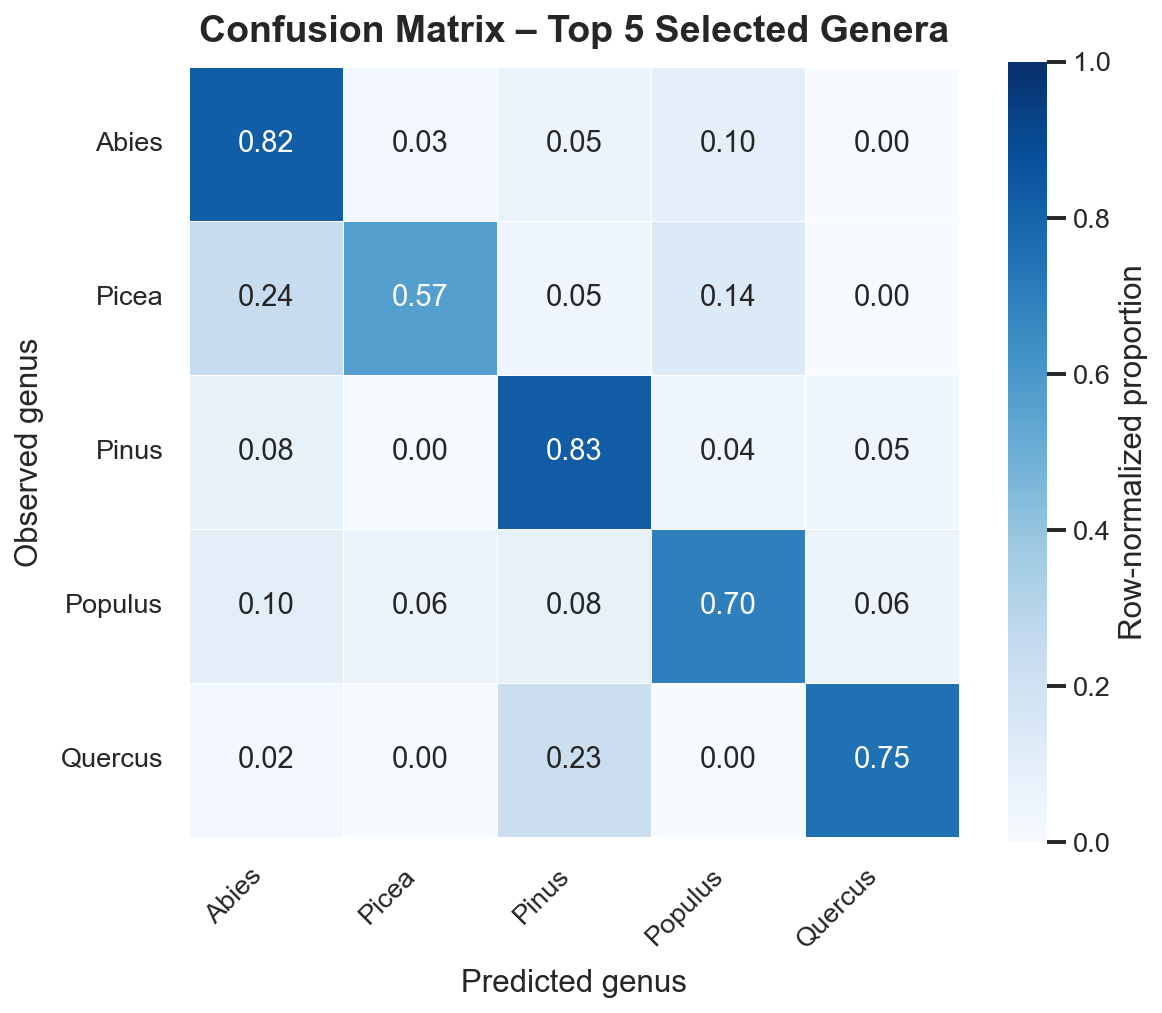}
        \caption{Top 5 genera}
        \label{fig:top5}
    \end{subfigure}
    
    \vspace{0.8em}
    
    \begin{subfigure}[t]{0.48\textwidth}
        \centering
        \includegraphics[width=\linewidth]{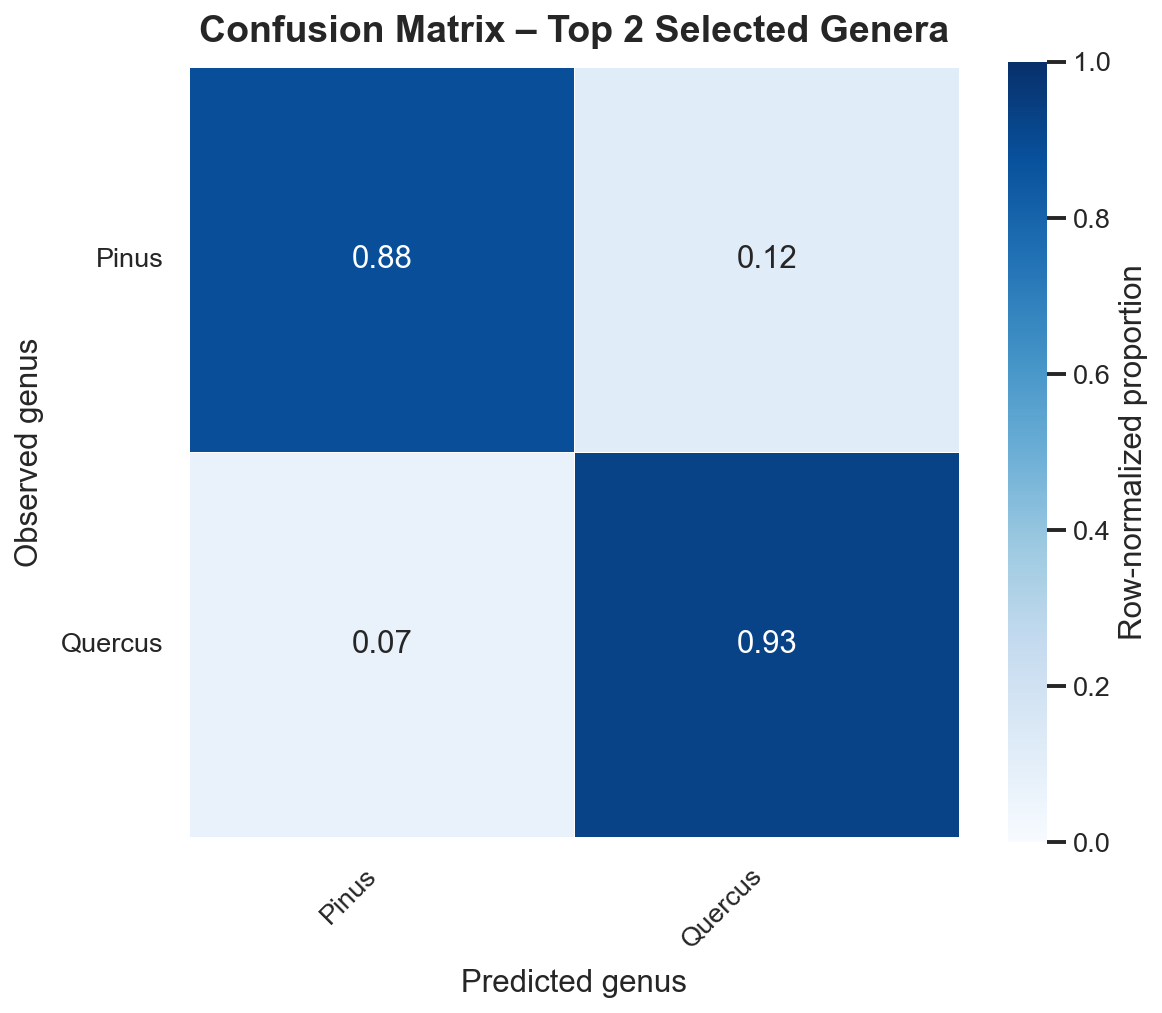}
        \caption{Top 2 genera}
        \label{fig:top2}
    \end{subfigure}
    
    \caption{\textbf{Comparison of classification results under different genus subsets.} Panels show results for the top 10, top 5, and top 2 genus settings.}
    \label{fig:top_sets}
\end{figure}

\begin{figure}[pos=htbp]
    \centering
    \includegraphics[width=\linewidth]{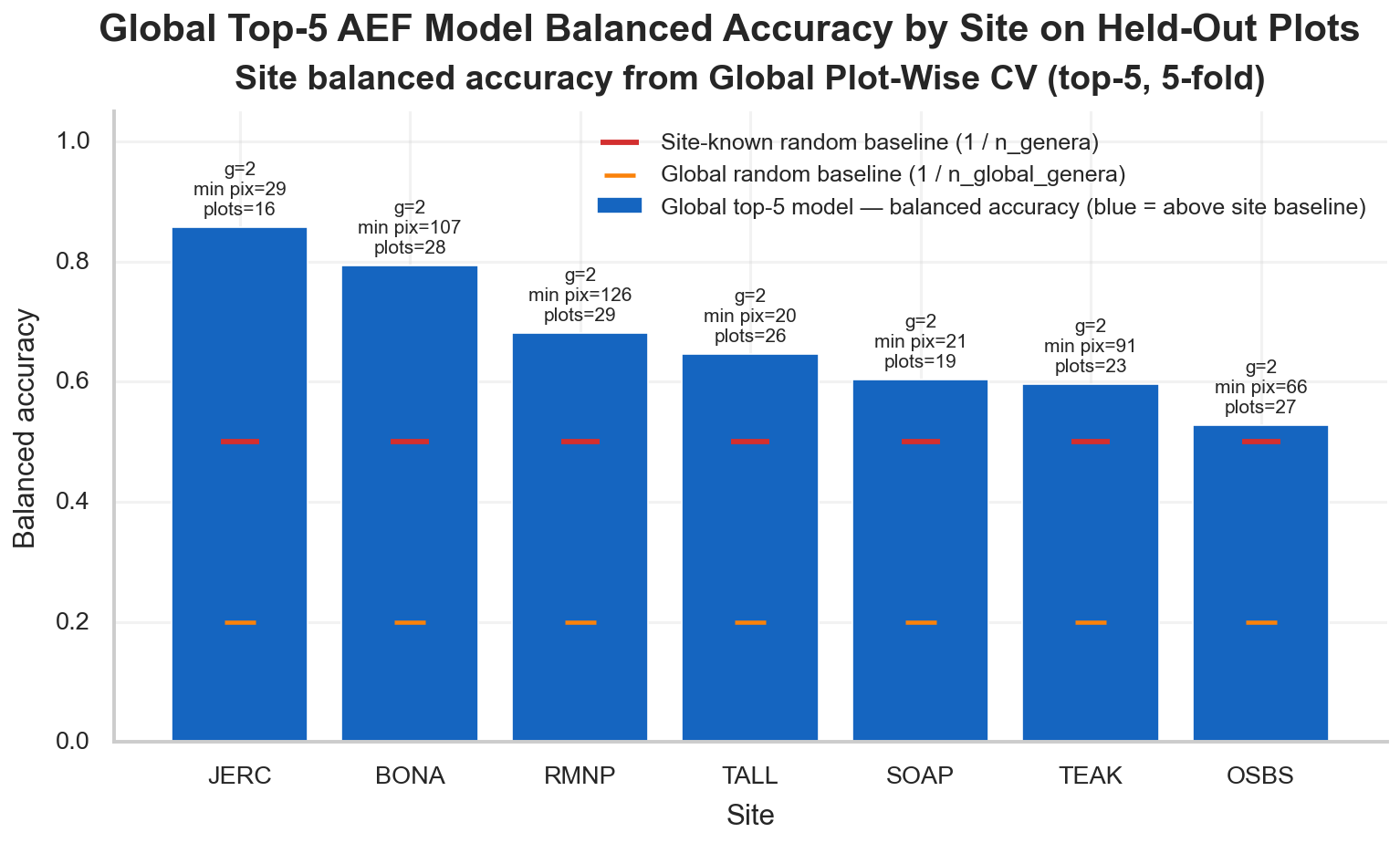}
    \caption{\textbf{Site specific evaluation.}}
    \label{fig:random_chance}
\end{figure}

The sequential genus-reduction experiment showed an overall improvement in AEF-only classification performance as the task was narrowed from the selected top 10 genera to smaller genus sets, although the trend was not perfectly monotonic at every step. At the top-10 setting, the model achieved an accuracy of 0.6770, macro-F1 of 0.6043, and balanced accuracy of 0.6377. Performance then increased substantially as the label space became smaller, with the strongest overall results observed at the top-3 setting, where accuracy reached 0.9014, macro-F1 reached 0.8955, and balanced accuracy reached 0.9123. The top-2 setting remained similarly strong, with accuracy of 0.8995, macro-F1 of 0.8931, and balanced accuracy of 0.9057, but it was slightly lower than the top-3 result. Relative to the top-10 model, the top-3 setting improved accuracy by +0.2244, macro-F1 by +0.2912, and balanced accuracy by +0.2746. These results indicate that a substantial part of the classification difficulty arises from the size and heterogeneity of the genus label space.The confusion matrices for top-10, top-5 and top-2 are shown in Figure~\ref{fig:top_sets}

Based on this reduction trend, we used the top-5 setting as the basis for the site-specific analysis. The retained top-5 genera were \textit{Pinus}, \textit{Quercus}, \textit{Populus}, \textit{Abies}, and \textit{Picea}. This top-5 subset achieved an accuracy of 0.7471, macro-F1 of 0.7219, and balanced accuracy of 0.7337. Compared with the top-10 model, this corresponds to gains of \texttt{+0.0701} in accuracy, \texttt{+0.1176} in macro-F1, and \texttt{+0.0960} in balanced accuracy. Although the top-4, top-3, and top-2 settings produced even higher scores, they also trivially simplified the task. The top-5 configuration therefore provided a practical compromise between performance and genus coverage.

When this global top-5 model was evaluated at the site level, 7 sites were retained for site-specific evaluation: BONA, JERC, OSBS, RMNP, SOAP, TALL, and TEAK. Across these retained sites, evaluation covered 1,960 held-out pixel-level samples from 168 plots.  As depicted in Figure~\ref{fig:random_chance}, six retained sites contained 2 focal genera, giving a site-known random baseline of 0.50, whereas RMNP contained 4 genera, giving a site-known random baseline of 0.25. The global random baseline was 0.20 because the site-specific model was fitted on 5 genera. Mean macro-F1 across the retained sites was 0.6357, and mean balanced accuracy was 0.6486. In balanced accuracy, the global AEF model exceeded both the site-known random baseline and the global random baseline at all 7 retained sites. The strongest site-level balanced accuracy was observed at JERC (0.8578), followed by BONA (0.7932) and TALL (0.6456). Lower but still above-chance performance was observed at SOAP (0.6029), TEAK (0.5957), OSBS (0.5274), and RMNP (0.5169). Overall, these results show that AEF retains useful discriminatory information under site-specific constraints, although performance remains more variable across sites than in the pooled global evaluation.

\paragraph{Research Question 5.}
\textbf{Does adding tree structure information improve performance in genus classification?}

\begin{figure}[pos=htbp]
    \centering
    \includegraphics[width=\linewidth]{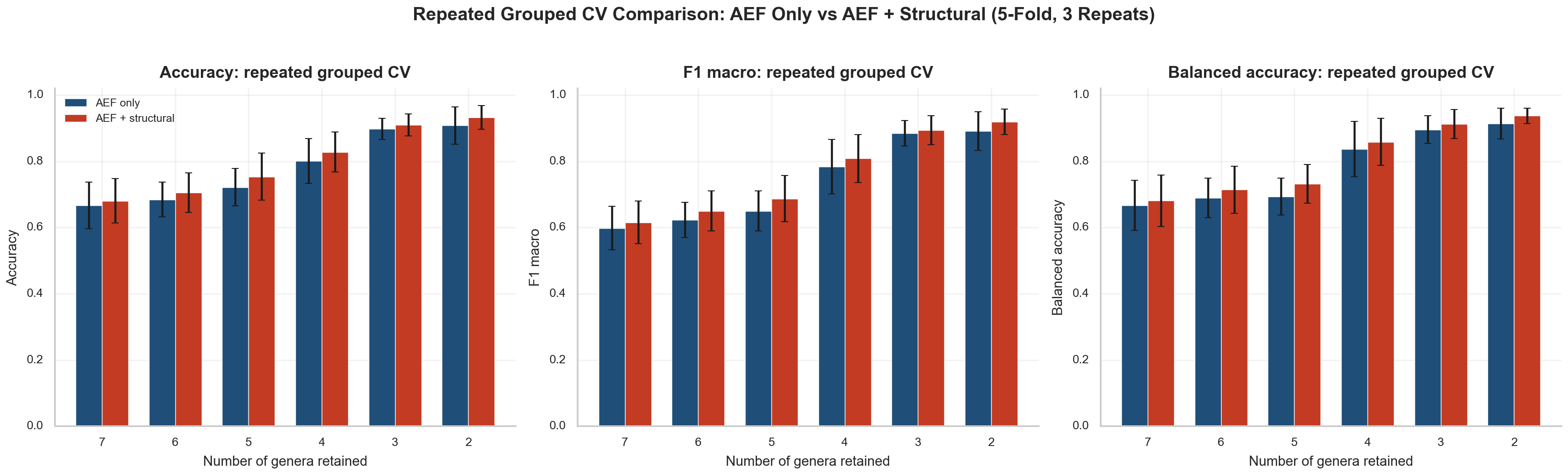}
    \caption{\textbf{AEF only vs AEF+Structural gain on N genera.}}
    \label{fig:structure_comparison}
\end{figure}

\begin{figure}[pos=htbp]
    \centering
    \includegraphics[width=\linewidth]{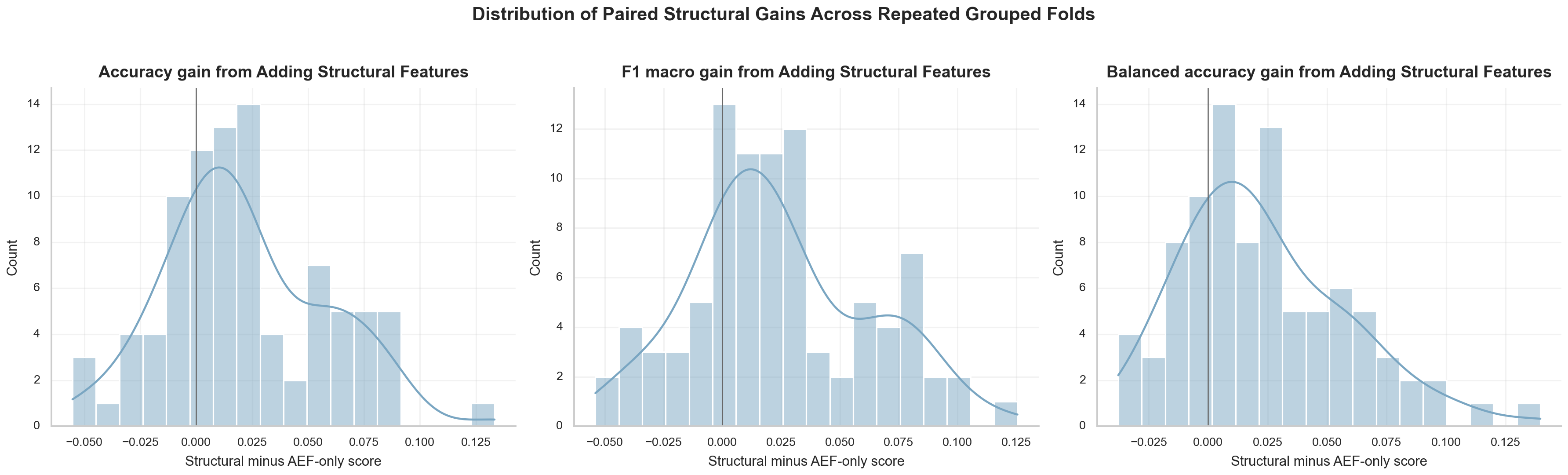}
    \caption{\textbf{Gain distribution across all repeated folds.}}
    \label{fig:gain_distribution}
\end{figure}

After the filtering and genus-selection steps, seven genera were retained for the repeated grouped cross-validation analysis. For each top-$N$ setting from $N=7$ to $N=2$, the analysis produced 15 valid paired evaluations. The number of complete-case rows decreased from 1,185 at $N=7$ to 702 at $N=2$ (Table~\ref{tab:data_sizes_results}).

Mean classification performance increased as the number of genera decreased (Table~\ref{tab:performance_results}). At every top-$N$ setting, the AEF + structural model had higher mean accuracy, macro-F1, and balanced accuracy than the AEF-only model. For example, at $N=7$, macro-F1 increased from 0.5982 to 0.6156. At $N=5$, macro-F1 increased from 0.6502 to 0.6874. At $N=2$, macro-F1 increased from 0.8918 to 0.9197.

The paired gain analysis showed positive mean structural gains for all top-$N$ settings and for all three reported metrics as shown in Table~\ref{tab:gain_results} and Figure~\ref{fig:structure_comparison}. The largest mean gains were observed at $N=5$, where adding structural variables increased accuracy by 0.0319, macro-F1 by 0.0372, and balanced accuracy by 0.0383. Positive mean gains were also observed at $N=6$, $N=4$, and $N=2$, while the gains were smaller at $N=7$ and $N=3$. Figure~\ref{fig:gain_distribution} shows the gain distributions across all folds. 

Corrected repeated-$k$-fold $t$-tests were then used to evaluate each comparison separately (Table~\ref{tab:inference_results}). None of the corrected two-sided $p$-values were below 0.05. The smallest corrected $p$-values were observed for macro-F1 at $N=2$ ($p=0.1524$), accuracy at $N=2$ ($p=0.1607$), and balanced accuracy at $N=5$ ($p=0.1671$). All corrected confidence intervals included zero. Therefore, although the mean structural gains were positive across all tested settings, the corrected repeated grouped cross-validation analysis did not provide statistically significant evidence for an improvement in classification performance at $\alpha=0.05$.

\begin{table}[pos=htbp]
\centering
\caption{Sample size and evaluation size for each top-$N$ setting.}
\label{tab:data_sizes_results}
\begin{tabular}{ccccc}
\toprule
Top-$N$ & Complete-case rows & Mean train size & Mean test size & Paired evaluations \\
\midrule
7 & 1185 & 948.0 & 237.0 & 15 \\
6 & 1127 & 901.6 & 225.4 & 15 \\
5 & 1065 & 852.0 & 213.0 & 15 \\
4 & 992  & 793.6 & 198.4 & 15 \\
3 & 858  & 686.4 & 171.6 & 15 \\
2 & 702  & 561.6 & 140.4 & 15 \\
\bottomrule
\end{tabular}
\end{table}

\begin{table}[pos=htbp]
\centering
\caption{Mean repeated grouped cross-validation performance ($\text{mean} \pm \text{SD}$) for the AEF-only and AEF + structural models.}
\label{tab:performance_results}
\resizebox{\textwidth}{!}{%
\begin{tabular}{ccccccc}
\toprule
Top-$N$ &
Accuracy, AEF only &
Accuracy, AEF + structural &
Macro-F1, AEF only &
Macro-F1, AEF + structural &
Balanced accuracy, AEF only &
Balanced accuracy, AEF + structural \\
\midrule
7 & $0.6665 \pm 0.0704$ & $0.6806 \pm 0.0668$ & $0.5982 \pm 0.0657$ & $0.6156 \pm 0.0639$ & $0.6667 \pm 0.0759$ & $0.6808 \pm 0.0776$ \\
6 & $0.6844 \pm 0.0524$ & $0.7051 \pm 0.0600$ & $0.6227 \pm 0.0529$ & $0.6502 \pm 0.0605$ & $0.6890 \pm 0.0598$ & $0.7142 \pm 0.0706$ \\
5 & $0.7219 \pm 0.0566$ & $0.7538 \pm 0.0710$ & $0.6502 \pm 0.0601$ & $0.6874 \pm 0.0701$ & $0.6933 \pm 0.0562$ & $0.7316 \pm 0.0583$ \\
4 & $0.8012 \pm 0.0679$ & $0.8278 \pm 0.0603$ & $0.7837 \pm 0.0821$ & $0.8088 \pm 0.0723$ & $0.8370 \pm 0.0836$ & $0.8586 \pm 0.0711$ \\
3 & $0.8979 \pm 0.0318$ & $0.9098 \pm 0.0330$ & $0.8846 \pm 0.0388$ & $0.8936 \pm 0.0439$ & $0.8957 \pm 0.0418$ & $0.9126 \pm 0.0440$ \\
2 & $0.9081 \pm 0.0562$ & $0.9330 \pm 0.0359$ & $0.8918 \pm 0.0585$ & $0.9197 \pm 0.0385$ & $0.9136 \pm 0.0465$ & $0.9371 \pm 0.0236$ \\
\bottomrule
\end{tabular}%
}
\end{table}

\begin{table}[pos=htbp]
\centering
\caption{Mean structural gain ($\text{AEF + structural} - \text{AEF only}$) across repeated grouped folds. Values are shown as $\text{mean} \pm \text{SD}$.}
\label{tab:gain_results}
\begin{tabular}{cccc}
\toprule
Top-$N$ & Accuracy gain & Macro-F1 gain & Balanced accuracy gain \\
\midrule
7 & $0.0141 \pm 0.0307$ & $0.0174 \pm 0.0314$ & $0.0141 \pm 0.0419$ \\
6 & $0.0207 \pm 0.0386$ & $0.0275 \pm 0.0352$ & $0.0252 \pm 0.0322$ \\
5 & $0.0319 \pm 0.0534$ & $0.0372 \pm 0.0582$ & $0.0383 \pm 0.0466$ \\
4 & $0.0266 \pm 0.0344$ & $0.0250 \pm 0.0342$ & $0.0216 \pm 0.0300$ \\
3 & $0.0119 \pm 0.0247$ & $0.0090 \pm 0.0268$ & $0.0169 \pm 0.0213$ \\
2 & $0.0248 \pm 0.0297$ & $0.0280 \pm 0.0327$ & $0.0235 \pm 0.0329$ \\
\bottomrule
\end{tabular}
\end{table}

\begin{table}[pos=htbp]
\centering
\caption{Corrected repeated-$k$-fold $t$-test results for structural gains.}
\label{tab:inference_results}
\resizebox{\textwidth}{!}{%
\begin{tabular}{ccccc}
\toprule
Top-$N$ & Metric & Mean gain & Corrected 95\% CI & Corrected $p$-value \\
\midrule
7 & Accuracy gain & 0.0141 & [-0.0233, 0.0514] & 0.4326 \\
7 & Macro-F1 gain & 0.0174 & [-0.0207, 0.0555] & 0.3436 \\
7 & Balanced accuracy gain & 0.0141 & [-0.0367, 0.0650] & 0.5609 \\
6 & Accuracy gain & 0.0207 & [-0.0261, 0.0675] & 0.3587 \\
6 & Macro-F1 gain & 0.0275 & [-0.0151, 0.0701] & 0.1881 \\
6 & Balanced accuracy gain & 0.0252 & [-0.0138, 0.0643] & 0.1878 \\
5 & Accuracy gain & 0.0319 & [-0.0327, 0.0965] & 0.3078 \\
5 & Macro-F1 gain & 0.0372 & [-0.0332, 0.1076] & 0.2762 \\
5 & Balanced accuracy gain & 0.0383 & [-0.0180, 0.0946] & 0.1671 \\
4 & Accuracy gain & 0.0266 & [-0.0151, 0.0682] & 0.1925 \\
4 & Macro-F1 gain & 0.0250 & [-0.0163, 0.0664] & 0.2148 \\
4 & Balanced accuracy gain & 0.0216 & [-0.0146, 0.0578] & 0.2220 \\
3 & Accuracy gain & 0.0119 & [-0.0181, 0.0418] & 0.4091 \\
3 & Macro-F1 gain & 0.0090 & [-0.0233, 0.0414] & 0.5585 \\
3 & Balanced accuracy gain & 0.0169 & [-0.0088, 0.0426] & 0.1809 \\
2 & Accuracy gain & 0.0248 & [-0.0111, 0.0608] & 0.1607 \\
2 & Macro-F1 gain & 0.0280 & [-0.0117, 0.0676] & 0.1524 \\
2 & Balanced accuracy gain & 0.0235 & [-0.0164, 0.0634] & 0.2269 \\
\bottomrule
\end{tabular}%
}
\end{table}

\paragraph{Research Question 6.}
\textbf{Would higher spatial purity, induced by higher spatial resolution, of AEF pixels improve species classification performance?
}

\begin{figure}[pos=htbp]
    \centering
    \includegraphics[width=\linewidth]{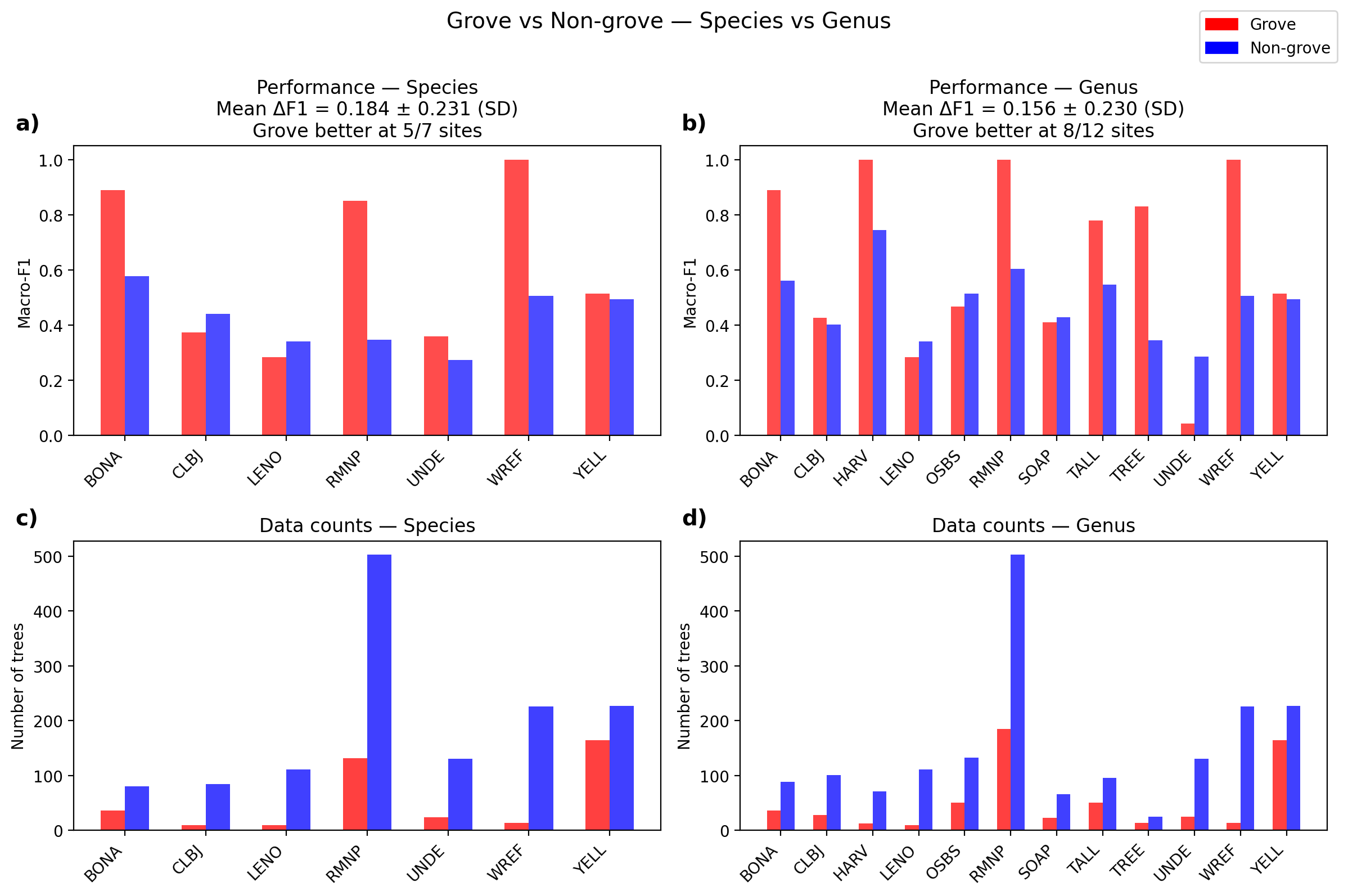}
    \caption{\textbf{Effect of grove-based filtering on classification performance.}
Top row: Macro-$F_1$ scores comparing grove-filtered (red) and non-grove (blue) samples at the species (a) and genus (b) levels. Reported mean $\Delta F_1$ values summarize the grove minus non-grove performance across sites. Bottom row: Corresponding sample counts for species (c) and genus (d) analyses. Grove filtering reduces within-pixel species heterogeneity but also decreases sample size. Overall, grove-filtered samples tend to achieve higher performance, consistent with the hypothesis that spectral mixing at 10\,m resolution limits classification accuracy.}
    \label{fig:RQ4}
\end{figure}

Figure~\ref{fig:RQ4} compares classification performance between grove-filtered and non-grove samples across sites. The top row shows macro-$F_1$ scores at both the species and genus levels, while the bottom row displays the corresponding sample counts.

At the species level, grove-filtered samples achieved a mean improvement of $\Delta F_1 = 0.184 \pm 0.231$ (SD), outperforming non-grove samples at 5 of 7 sites. At the genus level, grove filtering resulted in a mean improvement of $\Delta F_1 = 0.156 \pm 0.230$, with higher performance at 8 of 12 site-level comparisons. Generally, grove-filtered data performs better, suggesting that higher spatial purity induced by a higher spatial resolution of embeddings would increase performance. However, it is worth noting that grove filtering substantially reduces sample size (Figure~\ref{fig:RQ4}c--d), limiting statistical power.

\paragraph{Research Question 7.}
\textbf{Can a genus classification model trained on GBIF data perform well on NEON data?}

\begin{table}[pos=htbp]
\centering
\caption{Three-way comparison of within-source and cross-source genus classification performance using GBIF-anchored top-$N$ genus sets. GBIF$\rightarrow$GBIF denotes 5-fold stratified cross-validation within GBIF, GBIF$\rightarrow$NEON denotes direct transfer from GBIF to NEON without retraining, and NEON$\rightarrow$NEON denotes 5-fold grouped cross-validation within NEON using \textit{plotID} as the grouping variable.}
\label{tab:rq7_threeway_transfer}
\resizebox{\textwidth}{!}{%
\begin{tabular}{ccccccc}
\toprule
Top-$N$ &
GBIF$\rightarrow$GBIF BAcc &
GBIF$\rightarrow$GBIF Macro-F1 &
GBIF$\rightarrow$NEON BAcc &
GBIF$\rightarrow$NEON Macro-F1 &
NEON$\rightarrow$NEON BAcc &
NEON$\rightarrow$NEON Macro-F1 \\
\midrule
9 & 0.4369 & 0.3420 & 0.3378 & 0.2881 & 0.6178 & 0.6190 \\
8 & 0.4304 & 0.3650 & 0.3765 & 0.3595 & 0.6379 & 0.6407 \\
7 & 0.4664 & 0.3874 & 0.3780 & 0.3666 & 0.6781 & 0.6779 \\
6 & 0.4769 & 0.4230 & 0.3429 & 0.3284 & 0.6458 & 0.6423 \\
5 & 0.5083 & 0.4597 & 0.3068 & 0.3082 & 0.6964 & 0.7037 \\
4 & 0.5664 & 0.5152 & 0.4502 & 0.4490 & 0.7428 & 0.7476 \\
3 & 0.6379 & 0.6370 & 0.6904 & 0.6790 & 0.7790 & 0.7656 \\
2 & 0.7507 & 0.7499 & 0.7062 & 0.6933 & 0.8145 & 0.8092 \\
\bottomrule
\end{tabular}%
}
\end{table}

Across the three evaluation settings, performance generally improved as the number of retained genera decreased, but the magnitude and stability of improvement differed substantially among GBIF$\rightarrow$GBIF, GBIF$\rightarrow$NEON, and NEON$\rightarrow$NEON. Within GBIF, balanced accuracy increased from 0.4369 at top-9 to 0.7507 at top-2, while macro-F1 increased from 0.3420 to 0.7499. This indicates that the filtered GBIF data contain learnable genus-level signal in the AEF feature space, but that the signal becomes much clearer when the label space is restricted.

Direct GBIF$\rightarrow$NEON transfer was weaker and less stable. Transfer performance was low for the larger and intermediate label sets, with macro-F1 values of 0.2881 at top-9, 0.3666 at top-7, and 0.3082 at top-5. Performance improved substantially for the smaller label sets, reaching 0.6790 macro-F1 at top-3 and 0.6933 macro-F1 at top-2. Thus, GBIF-trained models can transfer some genus-level information to NEON, but transfer performance depends strongly on which genera remain in the prediction set.

The NEON$\rightarrow$NEON setting produced the strongest performance across all top-$N$ settings. Macro-F1 ranged from 0.6190 at top-9 to 0.8092 at top-2, consistently exceeding both GBIF$\rightarrow$GBIF and GBIF$\rightarrow$NEON. This indicates that the same AEF features are substantially more predictive when the model is trained directly on NEON labels. The gap between GBIF$\rightarrow$NEON and NEON$\rightarrow$NEON therefore suggests that the limitation is not only the AEF representation itself, but also the mismatch between GBIF supervision and the NEON target-domain classification problem.

Notably, GBIF$\rightarrow$NEON was not uniformly worse than GBIF$\rightarrow$GBIF. At top-3, GBIF$\rightarrow$NEON reached 0.6904 balanced accuracy and 0.6790 macro-F1, exceeding the corresponding GBIF$\rightarrow$GBIF values of 0.6379 and 0.6370. This exception suggests that some GBIF-trained decision boundaries can align well with NEON for restricted genus sets. However, because NEON$\rightarrow$NEON remained higher at the same top-3 setting, the broader pattern still indicates that target-domain NEON supervision provides the strongest classification performance.

\paragraph{Research Question 8.}
\textbf{Does reducing the set of prediction classes given prior species information increase classification performance?}

\begin{figure}[pos=htbp]
    \centering
    \includegraphics[width=\linewidth,height=0.68\textheight,keepaspectratio]{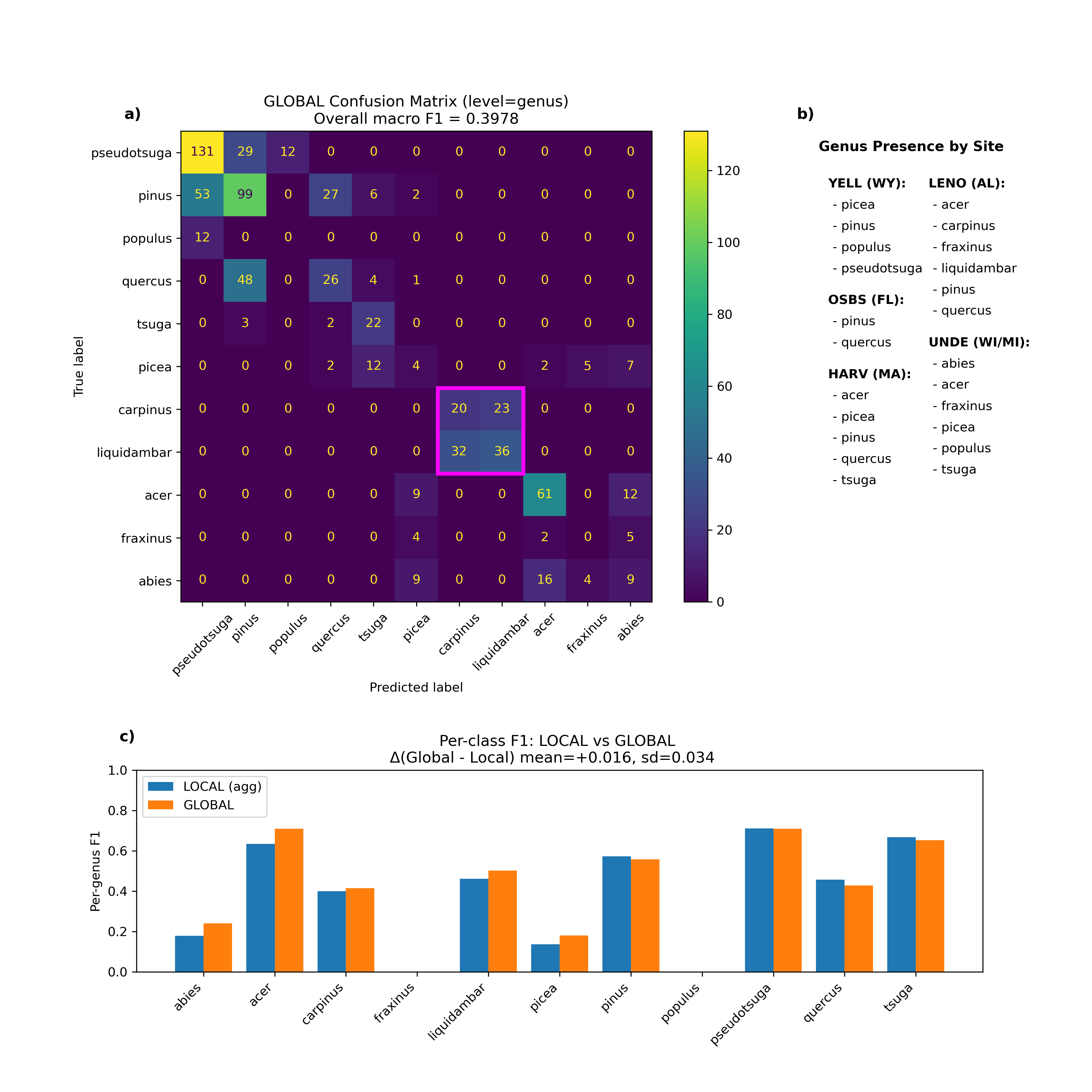}
    \caption{\textbf{Comparison of global and site-specific genus classification performance.}
(a) Confusion matrix for the global KNN model trained on pooled data from all five sites. Performance is summarized by the overall macro-$F_1$ computed from the aggregated plot-wise cross-validation predictions. (b) Genera present at each site within the 11-genus label set used for evaluation. (c) Per-genus $F_1$ scores for the global model and site-specific models. Site-specific performance is aggregated across sites using a support-weighted mean per genus. The difference $\Delta(\mathrm{Global} - \mathrm{Local})$ represents the per-genus improvement of the global model, with mean and standard deviation reported across genera. Confusion between \textit{Carpinus} and \textit{Liquidambar} is highlighted by the magenta square in (a).}
    \label{fig:RQ7}
\end{figure}

The global confusion matrix seen in Fig \ref{fig:RQ7}a indicates that genus-level classification performance using AlphaEarth embeddings is modest, with an overall $\mathrm{macro}\text{-}F_1 = 0.398$. The per-genus comparison between global and site-specific models shows broadly similar performance. On average, the global model achieved a slightly higher per-genus F1, with 
$\Delta_{\mathrm{Global-Local}} = 0.016 \pm 0.034$ (mean $\pm$ SD), 
indicating that the difference between modeling strategies is small relative to variability across genera.

Notably, \textit{Populus} (aspen) and \textit{Fraxinus} (ash) received no correct predictions under either modeling approach, indicating consistent difficulty distinguishing these genera in the current embedding space.

The confusion structure highlights a particularly informative case involving \textit{Carpinus} (hornbeam) and \textit{Liquidambar} (sweetgum), shown in the magenta box. Both genera occur exclusively at LENO (AL) within this dataset. They exhibit substantial mutual confusion but show no misclassification with genera absent from LENO. All off-block cells surrounding this pair are zero, indicating that predictions were restricted to genera present at the same site.

A similar pattern appears for \textit{Pseudotsuga} (Douglas-fir), which occurs only at YELL (WY). Misclassifications occur with other genera present at YELL (e.g., \textit{Pinus} and \textit{Populus}), with no confusion involving genera absent from that site.

These patterns indicate that misclassifications occur primarily among genera that co-occur at the same site, with little or no confusion involving genera absent from that site.

\section{Discussion}




\paragraph{Research Question 1.}
\textbf{Do AEF embeddings for a given species remain consistent across sites?}

Given the strong site-dominated pattern observed in Fig.~\ref{fig:RQ1} (all focal species with $F>>1$), our results suggest that AEF embeddings at 10m resolution encode local environmental context more strongly than individual tree species identity, making a single global species classifier based on AEF alone unlikely to generalize across ecologically distinct regions. A key factor is species and spectral mixing: because many tree crowns are smaller than 10m and forests are spatially heterogeneous, a single embedding pixel can contain multiple species, understory vegetation, shadows, and background signals, which can dilute or obscure species-specific spectral cues. In addition, interspecific variability across sites can be substantial due to local climate, hydrology, soils, and topographic influences on growth \citep{Lundgren2025ClimateGrowth, Arroyo2025IntraspecificTraitVariation}; for example, ponderosa pine trees at SOAP (CA) are on average 21.7m taller than ponderosas at RMNP (CO). Together, mixed-pixel composition and site-driven trait variation can dominate interspecific differences in the embedding space, accounting for the observed cross-site shifts in the same species. These findings motivate approaches that explicitly incorporate local priors, such as using nearby FIA or GBIF species occurrence records, and/or using domain-adaptive models that separate species signal from site context rather than assuming a site-invariant species signature.

\paragraph{Research Question 2.}
\textbf{How do different classification heads compare when using AEF embeddings for local genus classification?}

The different classifier heads produced broadly similar results across the full range of top-$N$ settings. Although some models performed slightly better at particular values of $N$, the differences were generally small. \textsc{TabPFN} and Random Forest were the strongest overall, with RBF SVM also performing well, while KNN was consistently the weakest. Still, the gap between the best and worst models was not large enough to suggest that classifier choice is the main factor controlling performance.

The results suggest that most of the support for classification is ingrained into the AEF embedding space itself. Once the embeddings are provided, many standard classifiers can recover similar levels of signal. If the feature space were poorly organized, then one would expect more flexible classifiers to separate themselves clearly from simpler ones. Instead, the narrow spread across models suggests that the representation is doing most of the work, while the classifier head mainly adjusts the decision boundary based on information already present.

Despite this, accurate classification remains nontrivial. The similarity across classifiers more likely indicates that all models are operating under the same limitation. That limitation is the quality of the representation relative to the classification target. Mixed pixels, local ecological context, and label ambiguity still constrain performance, so even better classifier heads cannot recover signals that are not clearly present in the features. This is why the best models differ only modestly from the others.

Overall, the results suggest that effort is less likely to pay off through increasingly complex classifier design and more likely to pay off through better data and better representations. In this study, AEF appears sufficiently rich that simple, standard classifiers are already competitive. We therefore fixed \textsc{TabPFN} as the classifier for the remaining analyses, not because it dramatically outperformed all alternatives, but because it was consistently strong and allowed later comparisons to focus on feature representations rather than classifier choice. Future gains will likely come from cleaner supervision, better spatial purity, or stronger upstream feature learning rather than from more elaborate downstream models.

\paragraph{Research Question 3.}
\textbf{How does AEF perform in tree genus classification compared to a traditional multi-sensor baseline?}

Our results suggest that AEF provides a stronger feature representation for local genus classification than conventional satellite-derived inputs assembled from optical indices, SAR, PALSAR, and topography. Although the margin over the full multisensor baseline was modest, AEF consistently performed best across all major metrics, including accuracy, macro-F1, recall, precision, and MCC. This may suggests that the AEF representation is not simply compressing the same multisensor information into a smaller vector, but is learning a more useful organization of the data for downstream classification.

One likely reason is that foundation models can integrate heterogeneous Earth observation signals more robustly than manual feature engineering. Traditional satellite inputs are often sensitive to cloud contamination, acquisition inconsistency, seasonal gaps, sensor noise, and handcrafted index choices. AEF, by contrast, is trained to learn a unified latent representation from a large and diverse set of multimodal data. That latent space may encode broader environmental context, nonlinear cross-sensor relationships, and stable ecological patterns that are difficult to recover from manually selected indices alone. In practice, this means that AEF may be better able to smooth over noise, gaps, and bias present in conventional satellite stacks, while still retaining taxonomically relevant information.

The gain over the full multisensor baseline was modest rather than transformative, suggesting that the underlying task remains difficult. In other words, the problem is not merely one of feature richness. Even a strong multimodal foundation representation still struggles with the crown-level taxonomy under 10m support. So while AEF appears to be a more effective starting point than conventional satellite variables, it should be interpreted as an incremental step toward better tree classification rather than a complete solution. Additionally, this comparison cannot isolate how much of AEF’s advantage comes from the remote sensing signal itself versus ecological information encoded during pretraining, such as species occurrence patterns, because AEF is closed-source and its occurrence-related inputs cannot be removed for this study.

\paragraph{Research Question 4.}
\textbf{\textbf{Is AEF data alone useful for genus classification in site-specific cases with NEON data?} }

Our results indicate that AEF alone contains useful genus-level information, particularly when the analysis is limited to a smaller and better-supported set of genera. Performance generally improved as the genus set was reduced, and the top-5 configuration offered a reasonable balance between classification performance and genus coverage. When predictions from the global top-5 model were summarized separately by site, balanced accuracy exceeded both random-chance baselines at all seven retained sites. However, performance varied noticeably among sites, showing that the genus signal in AEF is not equally strong in every setting.

The improvement from genus reduction should not be attributed to the number of classes alone. At each step, the least-supported genus was removed, so the smaller tasks also contained more common and better-sampled genera. The results therefore show that AEF performs better on a smaller, better-supported label set, rather than proving that class reduction by itself causes the improvement. This also helps explain the connection with RQ1: AEF can be strongly structured by site while still containing enough genus-related information for useful classification.

An important limitation is that RQ4 used plot-wise, not site-wise, cross-validation. The model was tested on held-out plots, but other plots from the same site could remain in the training data. The results therefore support genus classification for new plots within the represented NEON sites, but they do not demonstrate generalization to entirely unseen sites.

\paragraph{Research Question 5.}
\textbf{\textbf{Does adding tree structure information improve performance in genus classification?} }

Adding structural variables to the AEF embeddings produced small but consistent mean improvements across all tested top-$N$ settings. In every case, the AEF + structural model performed slightly better than the AEF-only model in accuracy, macro-F1, and balanced accuracy. This suggests that crown structure contains additional information relevant to separating genera, and that this information is not fully captured by the AEF embeddings alone.

However, the size of the improvement remained modest, and none of the corrected repeated-$k$-fold tests reached statistical significance at $\alpha = 0.05$. This means the observed gains were not sufficient to rule out fold-to-fold variation given the current sample size and evaluation design. The pattern is therefore suggestive, but not conclusive. In practical terms, the structural variables may provide support in tree genus classification, but they do not appear to significantly alter performance.

One likely reason is that the structural features themselves are noisy. They depend on crown delineation and CHM summaries, which both have errors in dense stands. When neighboring crowns are merged or crown boundaries are inaccurate, the resulting height and texture statistics may no longer describe a single tree cleanly. In that case, the added structural variables are only weak approximations of the true biological structure, which limits how much they can improve genus discrimination.

Another likely reason is that AEF already encodes part of the same broad environmental and structural context. If the embedding space already captures canopy condition, surrounding vegetation, and site-level gradients, then the remaining independent contribution from hand-derived structural variables may be limited. Overall, the results suggest that structural information can be complementary, but in the current workflow it provides only incremental benefit rather than a major improvement.

\paragraph{Research Question 6.}
\textbf{Would a higher spatial resolution of AEF embeddings increase performance in species classification?}

Although improvements are not uniform across sites and the quantity of data limits statistical power, the overall positive shift in macro-$F_1$ suggests that reduced within-pixel species mixing may enhance species classification performance. This suggests that higher spatial resolution in the embedding space could improve performance, as higher resolution would increase pixel purity. The 10m pixels used in our study are subject to significant spectral mixing, not only from trees of different species but also background noise such as understory vegetation. AEF is constrained to 10 m resolution in part because one of its primary high-resolution input datasets is Sentinel-2 imagery, whose finest native spatial resolution is 10 m. Higher-resolution satellite imagery, such as Vantor’s 0.3 m panchromatic and 1.2 m multispectral imagery \citep{Vantor2025WorldView2D}, could enable higher-resolution geospatial foundation model embeddings in the future. The observed benefits of grove filtering in our study motivate further research to increase the spatial resolution of remote sensing foundation models.

\paragraph{Research Question 7.}
\textbf{Can a genus classification model trained on GBIF data perform well on NEON data?}

The three-way comparison shows that GBIF contains useful genus-level signal, but that GBIF supervision does not replace NEON supervision. Within GBIF, performance improved as the label space was reduced, indicating that TabPFN could learn structure in the AEF feature space from GBIF occurrence records. Direct GBIF$\rightarrow$NEON transfer also improved for smaller genus sets and reached relatively strong performance at top-3 and top-2, showing that some GBIF-derived decision boundaries can transfer to NEON. However, NEON$\rightarrow$NEON produced the strongest performance across all top-$N$ settings, indicating that the same AEF features are more informative when the model is trained directly on structured NEON labels.

This result suggests that the main limitation is not simply whether GBIF contains signal, but whether that signal matches the NEON target-domain classification problem. GBIF observations are opportunistic occurrence records influenced by accessibility, observer preference, and species visibility, whereas NEON labels are tied to structured plot measurements and local canopy context. Even when genus labels and AEF features are matched, a GBIF point is not equivalent to a NEON dominant-genus pixel. Overall, GBIF is useful as supplementary supervision or as a source of broad ecological priors, but it should not be treated as a direct substitute for structured forest inventory data in crown- or pixel-level genus classification.

\paragraph{Research Question 8.}
\textbf{Does reducing the set of prediction classes given prior species information increase classification performance?}

The small difference in average per-genus macro-F1 between the global and site-specific models ($0.016 \pm 0.034$) suggests that there is insufficient statistical power to draw a conclusion about which model performs better. The site-level genus confusion patterns shown in Fig.~\ref{fig:RQ7}(a) indicate that misclassifications occur primarily among genera that share similar local environmental contexts. This observation further supports the notion that AEF learns more from site-level cues compared to species-separable signatures at large scales, consistent with the conclusions drawn from RQ1. Overall, we do not believe that site-level pruning of species labels is an important factor when classifying species with AEF.

\subsection{Sampling vs Scalability}

A broader caveat is that the difficulty of this task may be driven as much by the field inventory data labels as by the model or the features. NEON provides high-quality labels with much stronger ecological controls than citizen-science data, but those labels are sparse and limited to a few ecoclimatic domains. This makes NEON excellent for ecological monitoring, local benchmarking, and careful validation, but it is not the same as having dense, spatially continuous supervision for building a scalable GeoAI classifier. If the appearance of a species in remote sensing changes with climate, soils, topography, disturbance, and surrounding vegetation, then a model trained on isolated sites must extrapolate across large ecological gaps. In that setting, weak cross-site generalization should not be read only as a failure of AEF. It may also reflect a basic data limitation: the public field inventory labels are not sufficiently dense or spatially continuous to fully capture the geographic variation required for robust large-scale species mapping.

GBIF-style occurrence data does not fully solve this problem either. It is far more abundant and spatially widespread, but it is collected opportunistically rather than through a consistent sampling design. As a result, it contains strong biases toward roads, trails, populated areas, and species that people are more likely to notice or photograph. It also provides presence-only point observations rather than controlled measurements of local canopy composition or species dominance. This means GBIF offers broader coverage, but often with weaker ecological meaning for the specific task of crown- or pixel-level classification. In practice, NEON and GBIF differ in opposite ways: NEON has higher-quality labels but sparse and disjoint spatial coverage, while GBIF has broader coverage but noisier and more biased supervision. Taken together, these limitations suggest that scalable tree-species mapping will likely require either much denser and better distributed reference data, or new methods that combine high-quality local inventories with weaker but broader occurrence data in a more principled way.

AEF-based tree genus mapping should be viewed as an indirect classification problem. The model does not learn the taxonomic rule used by botanists, but statistical associations between genus labels and remotely sensed patterns such as seasonal variation, canopy condition, and environmental context. Because these patterns contain both transferable biological signal and site-specific ecological context, spatial information cannot be removed from the problem. The central question is therefore not whether the model uses location, but how much of its predictive skill remains when location changes. We propose that sampling should be designed to expose the same genus under a wide range of environmental and stand conditions, so that the model is forced to learn signals that travel across space rather than relying only on local ecological shortcuts. Generalization should then be quantified directly as the rate of performance decline with increasing spatial or ecological distance from the training sites.

To make the preceding argument more precise, we formalize AEF-based genus mapping as a distribution-learning problem under sparse, site-conditioned supervision.

\subsection{A Distributional View of Sampling, Generalization, and Scalability}
\label{sec:distributional_view}

AEF-based tree genus classification can be understood as a distribution learning problem rather than a direct taxonomic inference task. Let \(X \in \mathbb{R}^d\) denote the AEF embedding of a pixel and \(Y \in \mathcal{G}\) denote the species or genus label. The classifier learns a mapping \(\hat{f}: X \rightarrow Y\), which approximates the conditional distribution \(P(Y \mid X)\). However, the embedding \(X\) is not determined by taxonomy alone. Instead, it reflects a combination of biological traits, environmental conditions, and geographic context. As a result, the relationship between \(Y\) and \(X\) is stochastic, and the same genus may produce different feature patterns under different site conditions.

The feature distribution for a given genus is not constant across sites. For a genus \(g\), the conditional distribution \(P(X \mid Y=g, S)\) depends on the site \(S\), and in general,
\[
P(X \mid Y=g, S_i) \neq P(X \mid Y=g, S_j).
\]
This phenomenon is a form of \emph{domain shift} or \emph{dataset shift}, which is well known to degrade model performance when training and test distributions differ \citep{learning2009dataset, david2010impossibility}. Under plot-wise cross-validation, training and test samples often come from similar regions of feature space, so the model operates in an interpolation regime. In contrast, site-wise validation exposes the model to new regions of the feature distribution, requiring extrapolation and typically leading to substantial performance degradation.

This issue is fundamentally tied to how training data are sampled. Datasets such as NEON provide high-quality labels but limited spatial coverage, effectively sampling a sparse subset of the full population distribution \(P_{\mathrm{pop}}(X \mid Y)\). The observed training distribution \(P_{\mathrm{train}}(X \mid Y)\) therefore covers only part of the true feature space, often as disconnected clusters corresponding to individual sites. When test data fall outside this support, i.e., \(X_{\mathrm{test}} \notin \mathrm{supp}(P_{\mathrm{train}})\), the model is forced to extrapolate beyond its learned domain. This limitation cannot be resolved solely by increasing sample density within existing sites, as this does not expand coverage of the underlying distribution.

These observations suggest that scalability in species mapping depends more on expanding feature-space coverage than on increasing sample size. In particular, additional data must capture diverse ecological and compositional conditions across sites, rather than repeating similar conditions within a limited set of domains. Synthetic augmentation methods, such as GANs or SMOTE, can improve local density but generally cannot generate unseen ecological modes that are absent from the original data distribution \citep{wang2006classification}. Therefore, improving cross-site generalization requires sampling strategies that explicitly target distributional coverage across environments, enabling the model to learn relationships that are more stable under spatial variation.

\section{Conclusion}

Overall, this study shows that AlphaEarth Foundations embeddings are useful for tree genus classification, especially when the training data and test data come from similar sites and ecological settings. However, the results also show that performance drops when the model is evaluated at different sites, taxa, or environments that are poorly represented in the labels. This suggests that the main bottleneck is not simply the classifier, but the limited and uneven sampling of available field labels. Therefore, the following conclusions can be inferred:

\begin{itemize}
    \item AEF embeddings contain useful information for local genus classification.

    \item Performance is stronger when the label set is limited to common and well-sampled genera.

    \item Cross-site generalization remains difficult because the same genus can appear in different ecological settings across sites.

    \item All classifiers perform similarly, suggesting that using a more complex classifier is not the main solution.

    \item Future improvement will likely require better label coverage across sites, genera, and environmental conditions, rather than only changing the downstream model.
\end{itemize}

\printcredits

\section*{Declaration of competing interest}

The authors declare that they have no known competing financial interests or personal relationships that could have appeared to influence the work reported in this paper.

\section*{Data and Code Availability}
The processed datasets and code used in this study are available from the corresponding author upon request. The original datasets, including NEON vegetation observations, GBIF occurrence records, and AlphaEarth Foundations embeddings, are publicly accessible through their respective data providers.

\section*{Acknowledgements}
ET would like acknowledge support from NSF Awards \#2536549, \#2524950, \#1953333, and Edison International.

\bibliographystyle{cas-model2-names}
\bibliography{references}

@misc{USDA_NFI_overview_2025,
  author       = {U.S. Department of Agriculture, Forest Service Research and Development},
  title        = {Nationwide Forest Inventory (NFI) Program Overview},
  year         = {2025},
  howpublished = {\url{https://research.fs.usda.gov/programs/nfi}},
  note         = {Accessed: 05 February 2026},
}

@misc{NEON2026,
  author       = {{National Ecological Observatory Network}},
  title        = {NEON | National Ecological Observatory Network},
  year         = {2026},
  howpublished = {\url{https://www.neonscience.org/}},
  note         = {Accessed: 06 February 2026}
}

@misc{GBIFAbout,
  author       = {{Global Biodiversity Information Facility}},
  title        = {What is GBIF?},
  year         = {2024},
  howpublished = {\url{https://www.gbif.org/what-is-gbif}},
  note         = {Accessed: 06 February 2026}
}

@misc{GBIFHome2020,
  author       = {{GBIF.org}},
  title        = {GBIF Home Page},
  year         = {2020},
  howpublished = {\url{https://www.gbif.org}},
  note         = {Accessed: 06 February 2026}
}

@misc{GBIFCitizenScience2025,
  author       = {{GBIF.org}},
  title        = {Citizen science},
  year         = {2025},
  howpublished = {\url{https://www.gbif.org/citizen-science}},
  note         = {Accessed: 06 February 2026}
}

@misc{iNatDataQuality2025,
  author       = {{iNaturalist}},
  title        = {What is the Data Quality Assessment and how do observations qualify to become Research Grade?},
  year         = {2025},
  howpublished = {\url{https://help.inaturalist.org/en/support/solutions/articles/151000169936-what-is-the-data-quality-assessment-and-how-do-observations-qualify-to-become-research-grade-}},
  note         = {Accessed: 06 February 2026}
}

@article{Meyer2016,
  author  = {Meyer, Carsten and Weigelt, Patrick and Kreft, Holger and Lambers, Jan H. R.},
  title   = {Multidimensional biases, gaps and uncertainties in global plant occurrence information},
  journal = {Ecology Letters},
  year    = {2016},
  volume  = {19},
  number  = {8},
  pages   = {992--1006}
}

@article{Boakes2010,
  author  = {Boakes, Elizabeth H. and McGowan, Philip J. K. and Fuller, Richard A. and Chang-qing, Ding and Clark, Neil E. and O'Connor, Kate and Mace, Georgina M.},
  title   = {Distorted views of biodiversity: spatial and temporal bias in species occurrence data},
  journal = {PLoS Biology},
  year    = {2010},
  volume  = {8},
  number  = {6},
  pages   = {e1000385}
}

@article{phillips2009sample,
  title={Sample selection bias and presence-only distribution models: implications for background and pseudo-absence data},
  author={Phillips, Steven J and Dud{\'\i}k, Miroslav and Elith, Jane and Graham, Catherine H and Lehmann, Anthony and Leathwick, John and Ferrier, Simon},
  journal={Ecological applications},
  volume={19},
  number={1},
  pages={181--197},
  year={2009},
  publisher={Wiley Online Library},
  doi={10.1890/07-2153.1},
  pmid={19323182}
}

@article{Geldmann2016,
  author  = {Geldmann, Jonas and Heilmann-Clausen, Jacob and Holm, Thomas E. and Levinsky, Irina and Markussen, Bo and Olsen, Karsten and Rahbek, Carsten and T{\o}ttrup, Anders P.},
  title   = {What determines spatial bias in citizen science?},
  journal = {Biological Conservation},
  year    = {2016},
  volume  = {195},
  pages   = {246--254}
}

@misc{NEONDesign,
  author       = {{National Ecological Observatory Network}},
  title        = {NEON Science Design},
  year         = {2024},
  howpublished = {\url{https://www.neonscience.org/about/overview/design}},
  note         = {Accessed: 06 February 2026}
}

@misc{NEONVegStructure,
  doi = {},
  url = {https://data.neonscience.org/data-products/DP1.10098.001},
  author = {{National Ecological Observatory Network (NEON)}},
  language = {en},
  title = {Vegetation structure (DP1.10098.001)},
  publisher = {National Ecological Observatory Network (NEON)},
  year = {2026}
}

@misc{NEONAOP,
  author       = {{National Ecological Observatory Network}},
  title        = {Airborne Remote Sensing},
  year         = {2024},
  howpublished = {\url{https://www.neonscience.org/data-collection/airborne-remote-sensing}},
  note         = {Accessed: 06 February 2026}
}

@article{Healey2011,
  author  = {Sean P. Healey and Elizabeth Lapoint and Gretchen G. Moisen and Scott L. Powell},
  title   = {Maintaining the confidentiality of plot locations by exploiting the low sensitivity of forest structure models to different spectral extraction kernels},
  journal = {International Journal of Remote Sensing},
  year    = {2011},
  volume  = {32},
  number  = {1},
  pages   = {287--297},
  doi     = {10.1080/01431160903464120}
}

@article{DUBAYAH2020100002,
title = {The Global Ecosystem Dynamics Investigation: High-resolution laser ranging of the Earth’s forests and topography},
journal = {Science of Remote Sensing},
volume = {1},
pages = {100002},
year = {2020},
issn = {2666-0172},
doi = {https://doi.org/10.1016/j.srs.2020.100002},
url = {https://www.sciencedirect.com/science/article/pii/S2666017220300018},
author = {Ralph Dubayah and James Bryan Blair and Scott Goetz and Lola Fatoyinbo and Matthew Hansen and Sean Healey and Michelle Hofton and George Hurtt and James Kellner and Scott Luthcke and John Armston and Hao Tang and Laura Duncanson and Steven Hancock and Patrick Jantz and Suzanne Marselis and Paul L. Patterson and Wenlu Qi and Carlos Silva}
}

@article{joshi2017understanding,
  title={Understanding 'saturation' of radar signals over forests},
  author={Joshi, N and Mitchard, ETA and Brolly, M and Schumacher, J and Fern{\'a}ndez-Landa, A and Johannsen, VK and Marchamalo, M and Fensholt, R},
  journal={Scientific Reports},
  volume={7},
  number={1},
  pages={3505},
  year={2017},
  publisher={Nature Publishing Group},
  doi={10.1038/s41598-017-03469-3}
}

@article {Morford2025.12.12.694075,
	author = {Morford, Scott L. and Allred, Brady W. and Coons, Shea P. and Marcozzi, Anthony A. and McCord, Sarah E. and Smith, Joseph T. and Naugle, David E.},
	title = {A 0.6-meter resolution canopy height and structure model for the contiguous United States},
	elocation-id = {2025.12.12.694075},
	year = {2025},
	doi = {10.64898/2025.12.12.694075},
	publisher = {Cold Spring Harbor Laboratory},
	URL = {https://www.biorxiv.org/content/early/2025/12/16/2025.12.12.694075},
	eprint = {https://www.biorxiv.org/content/early/2025/12/16/2025.12.12.694075.full.pdf},
	journal = {bioRxiv}
}

@article{abolt2025deep,
  title        = {Deep-learning-based canopy height model generation from sub-meter resolution panchromatic satellite imagery},
  author       = {Abolt, Charles J. and Santos, Javier E. and Atchley, Adam L. and Wells, Lucas and Martin, Daithi and Parsons, Russell A. and Linn, Rodman R.},
  journal      = {Machine Learning: Science and Technology},
  year         = {2025},
  volume       = {6},
  number       = {015013},
  doi          = {10.1088/2632-2153/ada47e},
  url          = {https://www.fs.usda.gov/rm/pubs_journals/2025/rmrs_2025_abolt_c001.pdf}
}

@misc{brown2025alphaearthfoundationsembeddingfield,
      title={AlphaEarth Foundations: An embedding field model for accurate and efficient global mapping from sparse label data}, 
      author={Christopher F. Brown and Michal R. Kazmierski and Valerie J. Pasquarella and William J. Rucklidge and Masha Samsikova and Chenhui Zhang and Evan Shelhamer and Estefania Lahera and Olivia Wiles and Simon Ilyushchenko and Noel Gorelick and Lihui Lydia Zhang and Sophia Alj and Emily Schechter and Sean Askay and Oliver Guinan and Rebecca Moore and Alexis Boukouvalas and Pushmeet Kohli},
      year={2025},
      eprint={2507.22291},
      archivePrefix={arXiv},
      primaryClass={cs.CV},
      url={https://arxiv.org/abs/2507.22291}, 
}

@article{Agee1996,
author = {Agee, James},
year = {1996},
month = {01},
pages = {},
title = {Fire Ecology of Pacific Northwest Forests},
journal = {The Bark Beetles, Fuels, and Fire Bibliography}
}

@techreport{ScottBurgan2005,
  author      = {Scott, Joe H. and Burgan, Robert E.},
  title       = {Standard Fire Behavior Fuel Models: A Comprehensive Set for Use with Rothermel's Surface Fire Spread Model},
  institution = {US Department of Agriculture, Forest Service},
  year        = {2005},
  number      = {RMRS-GTR-153}
}

@article{Keane2001,
author = {Keane, Robert and Burgan, Robert and van Wagtendonk, Jan},
year = {2001},
month = {09},
pages = {301-319},
title = {Mapping wildland fuels for fire management across multiple scales: Integrating remote sensing, GIS, and biophysical modeling},
volume = {10},
journal = {International Journal of Wildland Fire},
doi = {10.1071/WF01028}
}

@article{FIRETEC,
    author = {Linn, Rodman and Reisner, Jon and Colman, Jonah J. and Winterkamp, Judith},
    title = {Studying wildfire behavior using FIRETEC},
    journal = {International Journal of Wildland Fire},
    volume = {11},
    number = {4},
    pages = {233-246},
    year = {2002},
    month = {11},
    issn = {1049-8001},
    doi = {10.1071/WF02007},
    url = {https://doi.org/10.1071/WF02007},
    eprint = {https://connectsci.au/wf/article-pdf/11/4/233/156243/wf02007.pdf},
}

@article{QUICFIRE,
title = {QUIC-fire: A fast-running simulation tool for prescribed fire planning},
journal = {Environmental Modelling \& Software},
volume = {125},
pages = {104616},
year = {2020},
issn = {1364-8152},
doi = {https://doi.org/10.1016/j.envsoft.2019.104616},
url = {https://www.sciencedirect.com/science/article/pii/S1364815219307388},
author = {R.R. Linn and S.L. Goodrick and S. Brambilla and M.J. Brown and R.S. Middleton and J.J. O'Brien and J.K. Hiers}
}

@misc{USFS_TreeMap,
  author       = {{U.S. Forest Service}},
  title        = {TreeMap: Tree-Level Model of United States Forests},
  year         = {n.d.},
  institution  = {USDA Forest Service, Fire Sciences Laboratory},
  howpublished = {\url{https://research.fs.usda.gov/firelab/products/dataandtools/treemap-tree-level-model-united-states-forests}},
  note         = {Accessed February 2026}
}

@dataset{USFS_TreeMap_Marcot,
  author       = {Marcot, Bruce G. and {{U.S. Forest Service}}},
  title        = {TreeMap Tree-Level Forest Modeling Dataset},
  year         = {n.d.},
  publisher    = {USDA Forest Service},
  howpublished = {\url{https://usfs.hub.arcgis.com/datasets/10760c83b9e44923bd3c18efdaa7319d/about}},
  note         = {ArcGIS Hub dataset, accessed February 2026}
}

@misc{USFS_TreeSpeciesParameters,
  author       = {{U.S. Forest Service}},
  title        = {Individual Tree Species Parameter Maps},
  year         = {n.d.},
  institution  = {USDA Forest Service},
  howpublished = {\url{https://www.fs.usda.gov/science-technology/data-tools-products/fhp-mapping-reporting/individual-tree-species-parameter-maps}},
  note         = {Accessed February 2026}
}

@article{FERREIRA2019119,
title = {Tree species classification in tropical forests using visible to shortwave infrared WorldView-3 images and texture analysis},
journal = {ISPRS Journal of Photogrammetry and Remote Sensing},
volume = {149},
pages = {119-131},
year = {2019},
issn = {0924-2716},
doi = {https://doi.org/10.1016/j.isprsjprs.2019.01.019},
url = {https://www.sciencedirect.com/science/article/pii/S0924271619300280},
author = {Matheus Pinheiro Ferreira and Fabien Hubert Wagner and Luiz E.O.C. Aragão and Yosio Edemir Shimabukuro and Carlos Roberto {de Souza Filho}}
}

@Article{rs13030479,
AUTHOR = {Yan, Shijie and Jing, Linhai and Wang, Huan},
TITLE = {A New Individual Tree Species Recognition Method Based on a Convolutional Neural Network and High-Spatial Resolution Remote Sensing Imagery},
JOURNAL = {Remote Sensing},
VOLUME = {13},
YEAR = {2021},
NUMBER = {3},
ARTICLE-NUMBER = {479},
URL = {https://www.mdpi.com/2072-4292/13/3/479},
ISSN = {2072-4292},
DOI = {10.3390/rs13030479}
}

@article{GougeonLeckie2006,
  author    = {Fran\c{c}ois A. Gougeon and Donald G. Leckie},
  title     = {The Individual Tree Crown Approach Applied to Ikonos Images of a Coniferous Plantation Area},
  journal   = {Photogrammetric Engineering \& Remote Sensing},
  volume    = {72},
  number    = {11},
  pages     = {1287--1297},
  year      = {2006},
  doi       = {10.14358/PERS.72.11.1287},
  url       = {https://doi.org/10.14358/PERS.72.11.1287}
}

@Article{f15050852,
AUTHOR = {Zhong, Lihui and Dai, Zhengquan and Fang, Panfei and Cao, Yong and Wang, Leiguang},
TITLE = {A Review: Tree Species Classification Based on Remote Sensing Data and Classic Deep Learning-Based Methods},
JOURNAL = {Forests},
VOLUME = {15},
YEAR = {2024},
NUMBER = {5},
ARTICLE-NUMBER = {852},
URL = {https://www.mdpi.com/1999-4907/15/5/852},
ISSN = {1999-4907},
DOI = {10.3390/f15050852}
}

@article{Beugnon2025,
  author = {Beugnon, R. and Albert, G. and H{\"a}hn, G. and et al.},
  title = {Improving forest ecosystem functions by optimizing tree species spatial arrangement},
  journal = {Nature Communications},
  volume = {16},
  pages = {6286},
  year = {2025},
  doi = {10.1038/s41467-025-61389-7},
  url = {https://doi.org/10.1038/s41467-025-61389-7}
}

@article{BAI2024112639,
title = {Tree species diversity impacts on ecosystem services of temperate forests},
journal = {Ecological Indicators},
volume = {167},
pages = {112639},
year = {2024},
issn = {1470-160X},
doi = {https://doi.org/10.1016/j.ecolind.2024.112639},
url = {https://www.sciencedirect.com/science/article/pii/S1470160X24010963},
author = {Jialing Bai and Chunying Ren and Xinying Shi and Hengxing Xiang and Wenmin Zhang and Hailing Jiang and Yongxing Ren and Yanbiao Xi and Zongming Wang and Dehua Mao}
}

@article{Qiao2023,
  author = {Qiao, Y. and Zheng, G. and Du, Z. and Ma, X. and Li, J. and Moskal, L.M.},
  title = {Tree-Species Classification and Individual-Tree-Biomass Model Construction Based on Hyperspectral and LiDAR Data},
  journal = {Remote Sensing},
  volume = {15},
  pages = {1341},
  year = {2023},
  doi = {10.3390/rs15051341},
  url = {https://doi.org/10.3390/rs15051341}
}

@article{FASSNACHT201664,
title = {Review of studies on tree species classification from remotely sensed data},
journal = {Remote Sensing of Environment},
volume = {186},
pages = {64-87},
year = {2016},
issn = {0034-4257},
doi = {https://doi.org/10.1016/j.rse.2016.08.013},
url = {https://www.sciencedirect.com/science/article/pii/S0034425716303169},
author = {Fabian Ewald Fassnacht and Hooman Latifi and Krzysztof Stereńczak and Aneta Modzelewska and Michael Lefsky and Lars T. Waser and Christoph Straub and Aniruddha Ghosh}
}

@article{ESKERB2014,
  title={Mixed Pixel Clustering and Classification Techniques: A Review},
  author={E. S. K. E. R. B.},
  journal={International Journal on Recent and Innovation Trends in Computing and Communication},
  volume={2},
  number={5},
  pages={1054--1059},
  year={2014},
  doi={10.17762/ijritcc.v2i5.3111}
}

@article{ZHANG2006129,
title = {Intra- and inter-class spectral variability of tropical tree species at La Selva, Costa Rica: Implications for species identification using HYDICE imagery},
journal = {Remote Sensing of Environment},
volume = {105},
number = {2},
pages = {129-141},
year = {2006},
issn = {0034-4257},
doi = {https://doi.org/10.1016/j.rse.2006.06.010},
url = {https://www.sciencedirect.com/science/article/pii/S0034425706002409},
author = {Jinkai Zhang and Benoit Rivard and Arturo Sánchez-Azofeifa and Karen Castro-Esau}
}

@article{Zuo2025,
  title={Influence of Mountain Shadows on Forest-Dominant Tree Species Mapping and Its Response to Topographic Corrections},
  author={Zuo, X. and Xu, K. and Zhao, P. and others},
  journal={For. Sci.},
  volume={71},
  pages={625--656},
  year={2025},
  doi={10.1007/s44391-025-00029-5}
}

@Article{rs12142178,
AUTHOR = {Matsuoka, Masayuki and Moriya, Hitoshi and Yoshioka, Hiroki},
TITLE = {Correction of Canopy Shadow Effects on Reflectance in an Evergreen Conifer Forest Using a 3D Point Cloud},
JOURNAL = {Remote Sensing},
VOLUME = {12},
YEAR = {2020},
NUMBER = {14},
ARTICLE-NUMBER = {2178},
URL = {https://www.mdpi.com/2072-4292/12/14/2178},
ISSN = {2072-4292},
DOI = {10.3390/rs12142178}
}

@article{ZENG2020111511,
title = {A review of vegetation phenological metrics extraction using time-series, multispectral satellite data},
journal = {Remote Sensing of Environment},
volume = {237},
pages = {111511},
year = {2020},
issn = {0034-4257},
doi = {https://doi.org/10.1016/j.rse.2019.111511},
url = {https://www.sciencedirect.com/science/article/pii/S0034425719305309},
author = {Linglin Zeng and Brian D. Wardlow and Daxiang Xiang and Shun Hu and Deren Li}
}

@article{Ke10092011,
author = {Yinghai Ke and Lindi J. Quackenbush},
title = {A review of methods for automatic individual tree-crown detection and delineation from passive remote sensing},
journal = {International Journal of Remote Sensing},
volume = {32},
number = {17},
pages = {4725--4747},
year = {2011},
publisher = {Taylor \& Francis},
doi = {10.1080/01431161.2010.494184},
URL = { 
        https://doi.org/10.1080/01431161.2010.494184
},
eprint = { 
        https://doi.org/10.1080/01431161.2010.494184
}
}

@article{Dalponte2016,
  title={Tree-centric mapping of forest carbon density from airborne laser scanning and hyperspectral data},
  author={Dalponte, M. and Coomes, D. A.},
  journal={Remote Sensing of Environment},
  volume={186},
  pages={550--561},
  year={2016},
  doi={10.1016/j.rse.2016.09.007}
}

@article{MAYRA2021112322,
title = {Tree species classification from airborne hyperspectral and LiDAR data using 3D convolutional neural networks},
journal = {Remote Sensing of Environment},
volume = {256},
pages = {112322},
year = {2021},
issn = {0034-4257},
doi = {https://doi.org/10.1016/j.rse.2021.112322},
url = {https://www.sciencedirect.com/science/article/pii/S0034425721000407},
author = {Janne Mäyrä and Sarita Keski-Saari and Sonja Kivinen and Topi Tanhuanpää and Pekka Hurskainen and Peter Kullberg and Laura Poikolainen and Arto Viinikka and Sakari Tuominen and Timo Kumpula and Petteri Vihervaara}
}

@article{Michalowska2021,
  title={A Review of Tree Species Classification Based on Airborne LiDAR Data and Applied Classifiers},
  author={Michałowska, M. and Rapiński, J.},
  journal={Remote Sens.},
  volume={13},
  pages={353},
  year={2021},
  doi={10.3390/rs13030353}
}

@Manual{Woolsey,
  title = {cloud2trees: Aerial point cloud data to forest inventory tree lists},
  author = {George Woolsey},
  year = {2026},
  note = {R package version 0.7.9},
  url = {https://georgewoolsey.github.io/cloud2trees/},
}

@article{TORRES20129,
title = {GMES Sentinel-1 mission},
journal = {Remote Sensing of Environment},
volume = {120},
pages = {9-24},
year = {2012},
note = {The Sentinel Missions - New Opportunities for Science},
issn = {0034-4257},
doi = {https://doi.org/10.1016/j.rse.2011.05.028},
url = {https://www.sciencedirect.com/science/article/pii/S0034425712000600},
author = {Ramon Torres and Paul Snoeij and Dirk Geudtner and David Bibby and Malcolm Davidson and Evert Attema and Pierre Potin and BjÖrn Rommen and Nicolas Floury and Mike Brown and Ignacio Navas Traver and Patrick Deghaye and Berthyl Duesmann and Betlem Rosich and Nuno Miranda and Claudio Bruno and Michelangelo L'Abbate and Renato Croci and Andrea Pietropaolo and Markus Huchler and Friedhelm Rostan}
}

@article{mcgaughey2024tree,
  title={Tree Species Classification Based on Upper Crown Morphology Captured by Uncrewed Aircraft System Lidar Data},
  author={McGaughey, R.J. and Kruper, A. and Bobsin, C.R. and Bormann, B.T.},
  journal={Remote Sensing},
  volume={16},
  number={4},
  pages={603},
  year={2024},
  doi={10.3390/rs16040603}
}

@article{HAKULA2023100039,
title = {Individual tree segmentation and species classification using high-density close-range multispectral laser scanning data},
journal = {ISPRS Open Journal of Photogrammetry and Remote Sensing},
volume = {9},
pages = {100039},
year = {2023},
issn = {2667-3932},
doi = {https://doi.org/10.1016/j.ophoto.2023.100039},
url = {https://www.sciencedirect.com/science/article/pii/S2667393223000108},
author = {Aada Hakula and Lassi Ruoppa and Matti Lehtomäki and Xiaowei Yu and Antero Kukko and Harri Kaartinen and Josef Taher and Leena Matikainen and Eric Hyyppä and Ville Luoma and Markus Holopainen and Ville Kankare and Juha Hyyppä}
}

@InProceedings{Guo_2024_CVPR,
    author    = {Guo, Xin and Lao, Jiangwei and Dang, Bo and Zhang, Yingying and Yu, Lei and Ru, Lixiang and Zhong, Liheng and Huang, Ziyuan and Wu, Kang and Hu, Dingxiang and He, Huimei and Wang, Jian and Chen, Jingdong and Yang, Ming and Zhang, Yongjun and Li, Yansheng},
    title     = {SkySense: A Multi-Modal Remote Sensing Foundation Model Towards Universal Interpretation for Earth Observation Imagery},
    booktitle = {Proceedings of the IEEE/CVF Conference on Computer Vision and Pattern Recognition (CVPR)},
    month     = {June},
    year      = {2024},
    pages     = {27672-27683}
}

@article{wu2025semantic,
  author       = {Wu, Kang and Zhang, Yingying and Ru, Lixiang and Dang, Bo and Lao, Jiangwei and Yu, Lei and Luo, Junwei and Zhu, Zifan and Sun, Yue and Zhang, Jiahao and Zhu, Qi and Wang, Jian and Yang, Ming and Chen, Jingdong and Zhang, Yongjun and Li, Yansheng},
  title        = {A semantic‑enhanced multi‑modal remote sensing foundation model for Earth observation},
  journal      = {Nature Machine Intelligence},
  year         = {2025},
  doi          = {10.1038/s42256-025-01078-8},
  url          = {https://doi.org/10.1038/s42256-025-01078-8}
}

@inproceedings{zhu2025skysense,
  title={Skysense-o: Towards open-world remote sensing interpretation with vision-centric visual-language modeling},
  author={Zhu, Qi and Lao, Jiangwei and Ji, Deyi and Luo, Junwei and Wu, Kang and Zhang, Yingying and Ru, Lixiang and Wang, Jian and Chen, Jingdong and Yang, Ming and others},
  booktitle={Proceedings of the Computer Vision and Pattern Recognition Conference},
  pages={14733--14744},
  year={2025}
}

@article{luo2024skysensegpt,
  title={Skysensegpt: A fine-grained instruction tuning dataset and model for remote sensing vision-language understanding},
  author={Luo, Junwei and Pang, Zhen and Zhang, Yongjun and Wang, Tingzhu and Wang, Linlin and Dang, Bo and Lao, Jiangwei and Wang, Jian and Chen, Jingdong and Tan, Yihua and others},
  journal={arXiv preprint arXiv:2406.10100},
  year={2024}
}

@misc{feng2025tesseratemporalembeddingssurface,
      title={TESSERA: Temporal Embeddings of Surface Spectra for Earth Representation and Analysis}, 
      author={Zhengpeng Feng et al.},
      year={2025},
      eprint={2506.20380},
      archivePrefix={arXiv},
      primaryClass={cs.LG},
      url={https://arxiv.org/abs/2506.20380}, 
}

@article{Lundgren2025ClimateGrowth,
  author    = {Lundgren, A. and Strengbom, J. and Edvardsson, J. and Granath, G.},
  title     = {Unpacking climate effects on boreal tree growth: an analysis of tree-ring widths across temperature and soil moisture gradients},
  journal   = {Biogeosciences},
  year      = {2025},
  volume    = {22},
  pages     = {6427--6443},
  doi       = {10.5194/bg-22-6427-2025},
  url       = {https://doi.org/10.5194/bg-22-6427-2025}
}

@article{Arroyo2025IntraspecificTraitVariation,
  author  = {Arroyo, Eva and Muscarella, Robert and Uriarte, Mar{\'i}a},
  title   = {Intraspecific Trait Variation in Tree Species Responds to Environmental Heterogeneity at Range-Wide but Not Local Scales},
  journal = {Ecology and Evolution},
  year    = {2025},
  doi     = {10.1002/ece3.72224},
  url     = {https://doi.org/10.1002/ece3.72224}
}

@misc{Vantor2025WorldView2D,
  title        = {WorldView\texttrademark\ 2D: Unified tasking access to the highest-quality satellite imagery},
  author       = {{Vantor}},
  year         = {2025},
  note         = {Datasheet. Accessed: 2026-03-11},
  url          = {https://cdn.sanity.io/files/ava0h2e5/production/57bc3cb794c918a0e463037c0f51fe9fd59822d5.pdf},
}

@misc{learning2009dataset,
  title={Dataset shift in machine learning},
  author={LEARNING, TASET SHIFT IN MACHINE},
  year={2009},
  publisher={The MIT Press}
}

@inproceedings{david2010impossibility,
  title={Impossibility theorems for domain adaptation},
  author={David, Shai Ben and Lu, Tyler and Luu, Teresa and P{\'a}l, D{\'a}vid},
  booktitle={Proceedings of the Thirteenth International Conference on Artificial Intelligence and Statistics},
  pages={129--136},
  year={2010},
  organization={JMLR Workshop and Conference Proceedings}
}

@inproceedings{wang2006classification,
  title={Classification of imbalanced data by using the SMOTE algorithm and locally linear embedding},
  author={Wang, Juanjuan and Xu, Mantao and Wang, Hui and Zhang, Jiwu},
  booktitle={2006 8th international Conference on Signal Processing},
  volume={3},
  year={2006},
  organization={IEEE}
}

@article{keeley2025sequoia,
  title={Sequoia and Sequoiadendron: Two paleoendemic megatrees with markedly different adaptive responses to recent high-severity fires},
  author={Keeley, Jon E and Pausas, Juli G},
  journal={American journal of botany},
  volume={112},
  number={10},
  pages={e70089},
  year={2025},
  publisher={Wiley Online Library}
}

@article{coen2013wrf,
  title={WRF-Fire: coupled weather--wildland fire modeling with the weather research and forecasting model},
  author={Coen, Janice L and Cameron, Marques and Michalakes, John and Patton, Edward G and Riggan, Philip J and Yedinak, Kara M},
  journal={Journal of Applied Meteorology and Climatology},
  volume={52},
  number={1},
  pages={16--38},
  year={2013}
}

@techreport{coen2013cawfe,
  author      = {Coen, Janice L.},
  title       = {Modeling wildland fires: A description of the Coupled Atmosphere-Wildland Fire Environment model (CAWFE)},
  institution = {National Center for Atmospheric Research},
  year        = {2013},
  number      = {NCAR/TN-500+STR},
  address     = {Boulder, CO},
  doi         = {10.5065/D69G5JVG},
  url         = {https://doi.org}
}

@article{SHAIK2025104436,
title = {FUELVISION: A multimodal data fusion and multimodel ensemble algorithm for wildfire fuels mapping},
journal = {International Journal of Applied Earth Observation and Geoinformation},
volume = {138},
pages = {104436},
year = {2025},
issn = {1569-8432},
doi = {https://doi.org/10.1016/j.jag.2025.104436},
url = {https://www.sciencedirect.com/science/article/pii/S1569843225000834},
author = {Riyaaz Uddien Shaik and Mohamad Alipour and Eric Rowell and Bharathan Balaji and Adam Watts and Ertugrul Taciroglu}
}

@article{ma2026harvesting,
  title={Harvesting AlphaEarth: Benchmarking the geospatial foundation model for agricultural downstream tasks},
  author={Ma, Yuchi and Shen, Yawen and Swatantran, Anu and Lobell, David B},
  journal={International Journal of Applied Earth Observation and Geoinformation},
  volume={149},
  pages={105258},
  year={2026},
  publisher={Elsevier}
}

@article{seydi2025deep,
  title={Deep Learning-Based Burned Area Mapping Using Bi-Temporal Siamese Networks and AlphaEarth Foundation Datasets},
  author={Seydi, Seyd Teymoor},
  journal={arXiv preprint arXiv:2509.07852},
  year={2025}
}

@inproceedings{fang2026application,
  title={Application of AlphaEarth GeoFoundation Model for High-Accuracy Crop Yield Estimation},
  author={Fang, Jichao and Wu, Mingda and Zhang, Zhou and Luo, Wei},
  booktitle={Proceedings of the IEEE/CVF Winter Conference on Applications of Computer Vision},
  pages={1465--1474},
  year={2026}
}

@article{cai2026annual,
  title={Annual 10-m high-resolution cropland maps for Southeast Asia since 2019 using AlphaEarth embeddings},
  author={Cai, Yaotong and Li, Baoni and Liu, Xiaoye and Jiang, Xin and Zhu, Yakun and Luo, Shuxin and Qin, Yingzuo and Xie, Shudi and Ye, Jianhuai and Shen, Huizhong and others},
  journal={Earth System Science Data Discussions},
  volume={2026},
  pages={1--30},
  year={2026},
  publisher={G{\"o}ttingen, Germany}
}

@article{nadeau2003inference,
  author    = {Claude Nadeau and Yoshua Bengio},
  title     = {Inference for the Generalization Error},
  journal   = {Machine Learning},
  volume    = {52},
  number    = {3},
  pages     = {239--281},
  year      = {2003},
  doi       = {10.1023/A:1024068626366},
  url       = {https://doi.org/10.1023/A:1024068626366}
}

\end{document}